\pdfoutput=1
\documentclass[10pt,twocolumn,letterpaper]{article}

\usepackage[normalem]{ulem}
\usepackage[pagenumbers]{cvpr}

\usepackage{titletoc}
\usepackage{multirow}

\usepackage{pifont}
\providecommand{\cmark}{\ding{51}}
\providecommand{\xmark}{\ding{55}}

\providecommand{\na}{--}

\providecommand{\noapp}{\na & \na}

\providecommand{\figph}[3]{\IfFileExists{#1}{\includegraphics[width=#2]{#1}}{%
  \fbox{\parbox[c][#3][c]{\dimexpr#2-2\fboxsep-2\fboxrule\relax}{\centering Placeholder: \texttt{\detokenize{#1}}}}}}

\usepackage{listings}
\lstdefinestyle{prompt}{
  basicstyle=\scriptsize\ttfamily,
  breaklines=true, breakatwhitespace=true, breakindent=0pt,
  columns=fullflexible, keepspaces=true, showstringspaces=false,
  frame=single, framesep=4pt, xleftmargin=5pt, xrightmargin=5pt,
}

\usepackage{microtype}

\definecolor{cvprblue}{rgb}{0.21,0.49,0.74}
\usepackage[breaklinks,colorlinks,allcolors=cvprblue]{hyperref}

\def\confName{CVPR}
\def\confYear{2027}

\title{PartKey: Unlocking Part-Level 3D Generation in \\ Structured-Latent Models via Attention Probing}

\author{
Hubert Kompanowski$^{1*}$ \quad
Binh-Son Hua$^{1}$ \quad
Raghudeep Gadde $^{2}$ \quad
Varun Jampani$^{2}$ \\[4pt]
$^{1}$Trinity College Dublin \qquad $^{2}$Arcade AI \\[2pt]
{\small $^{*}$Work done during an internship at Arcade AI.}
}

\begin{document}
\twocolumn[{%
\renewcommand\twocolumn[1][]{#1}%
\maketitle
\vspace{-1.5em}
\begin{minipage}{\textwidth}
    \centering
    \captionsetup{type=figure}
    \IfFileExists{figures/teaser.jpg}{%
        \includegraphics[width=0.95\textwidth]{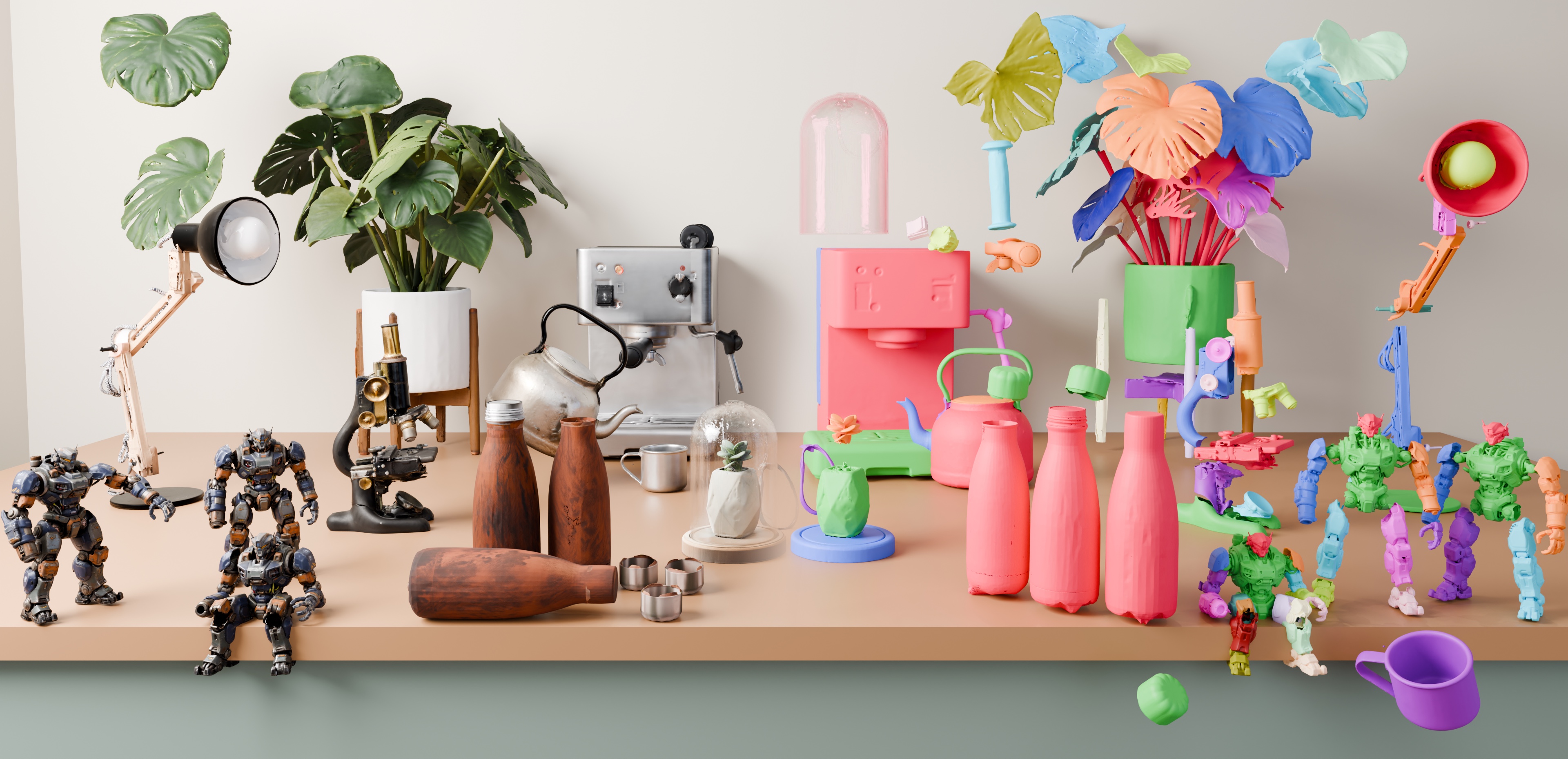}%
    }{%
        \fbox{\parbox[c][5cm][c]{0.95\textwidth}{\centering Placeholder: figures/teaser.jpg}}%
    }
    \captionof{figure}{\textbf{Annotation-free, controllable part-level 3D generation.}
    \textbf{PartKey} decomposes an object into complete, pre-assembled 3D parts using a frozen image-to-3D generator, with zero 3D part annotations.
    Part decomposition at any desired granularity is controlled via 2D priors including part masks (\emph{three robots}) and image editing (\emph{three bottles}).
    }
    \label{fig:teaser}
\end{minipage}
\vspace{0.5em}
}]

\vspace{-3mm}
\begin{abstract}
Structured-latent 3D generators synthesize detailed objects from a single image, yet produce a single monolithic mesh without part structure. Existing part-level methods rely on 3D part annotations, which are scarce, costly to scale, and lock models into fixed conventions for segmentation and connectivity. Rather than training on 3D part datasets, we ask: do pretrained object-level generators already understand parts? We find that they do—without part supervision, cross-attention naturally separates both visible and occluded regions of each part, routing visible cells to their image region and occluded cells to their part's contour. Building on this insight, we introduce PartKey, unlocking annotation-free 3D part generation from a frozen backbone in two stages: lightweight \emph{part probes} ($0.004\%$ of backbone parameters, trained solely on procedural primitives) distill internal features into full-resolution 3D segments, and \emph{in-place part completion} reuses the frozen generator to reconstruct missing interiors within the surrounding object's spatial context. Keeping the backbone unmodified allows 2D masks and image editing to control part granularity, setting a new state-of-the-art on part-level 3D benchmarks while preserving open-world generalization.
\end{abstract}

\section{Introduction}
\label{sec:intro}

Part-level 3D generation, which turns a single image into an assembly of complete 3D parts (\cref{fig:teaser}), is essential for graphics workflows such as interactive editing, articulated animation, and physical simulation.
These workflows require objects composed of separable, self-contained parts, each with complete geometry—including the interior hidden surfaces where parts meet.
While state-of-the-art structured-latent 3D generators~\cite{trellis,direct3ds2,trellis2} synthesize detailed, textured objects that generalize well to real photographs, they output a single monolithic mesh without part-level structure.

Existing solutions to part-level 3D generation follow two main paradigms: (1) Training a generator to synthesize parts directly~\cite{partcrafter,partpacker,omnipart,autopartgen}, or
(2) Segmenting a generated mesh and completing each piece with a part-trained model~\cite{holopart,xpart}.
Both approaches rely on 3D part supervision, creating a severe data bottleneck.
Curating 3D part datasets requires labor-intensive human annotation and verification; consequently, existing human-verified datasets cover only tens of thousands of objects~\cite{partnet,partverse,omnipart,partnext}, and even the largest annotated collections~\cite{fullpart} still represent only a small fraction of the object-level datasets used to train modern 3D generators~\cite{objaverse,trellis}.

Beyond limiting scale, 3D part supervision hardcodes task-dependent design choices into the model.
In practice, there is no single ground truth for how an object should be decomposed: whether a coffee mug is one piece or body-and-handle (\emph{segmentation}), how occluded geometry is reconstructed (\emph{completion}), and whether touching parts meet at open shells, sealed caps, or interlocking joints (\emph{connectivity}) each depend on the downstream application.
Yet supervised models bake the fixed conventions of their training meshes directly into their weights~\cite{partcrafter,partpacker,omnipart,fullpart,holopart,xpart}.

To obtain complete, controllable parts without any part supervision, we look inside the pretrained generator itself.
Because structured-latent generators~\cite{trellis,trellis2} build 3D shapes on a spatial grid by attending directly to 2D features from vision encoders like DINOv3~\cite{dinov3}, we ask a central question: \emph{does a generator trained only on whole objects already understand parts?}
Analyzing TRELLIS.2~\cite{trellis2} as a representative generator, we find that it does: having learned to lift 2D visual cues into 3D space, its cross-attention links 3D volume to 2D part regions far beyond simple line-of-sight projection.
Without ever seeing a part label, visible 3D regions attend to their corresponding part in the image, while camera-occluded regions infer their 3D extent by anchoring onto their part's 2D contour.

However, raw cross-attention operates at a coarse resolution and blurs across part seams.
To extract a crisp, full-resolution 3D segmentation from these internal features without 3D part datasets, we observe that once the generator provides the global part grouping, resolving precise part boundaries is a purely local, category-agnostic task.
We therefore introduce lightweight \emph{part probes}—comprising just 0.004\% of the generator's parameters and trained solely on procedurally generated assemblies of simple primitives—that read the frozen generator's attention maps and progressively segment the generated shape to full-resolution parts.

While probing yields accurate surface segments, slicing a generated mesh still leaves parts open along the internal seams where they meet.
Rather than training a separate completion network, we observe that the same frozen generator can complete each part if the task is formulated to match its native object-level training distribution.
Based on this insight, we introduce \emph{in-place part completion}, which reuses the unmodified generator to reconstruct each part's missing interior geometry from its known surface while attending to the surrounding object for spatial context, yielding complete, pre-aligned 3D parts.

Crucially, as the 3D backbone remains frozen, PartKey allows user control through frozen 2D priors on the input image (\cref{fig:teaser}): 2D masks specify part decomposition at any desired granularity, while optional 2D image editing reveals hidden joinery to control how parts connect in 3D.

Without any part annotations, PartKey achieves state-of-the-art performance on established part-level 3D generation benchmarks~\cite{fullpart,sampart3d}, outperforming part-supervised methods while preserving the object-level fidelity of the frozen generator.
Beyond standard benchmarks, it generalizes cleanly to in-the-wild images and, when paired with 2D image editing, unlocks fine-grained control over hidden part interfaces and downstream applications.

In summary, our main contributions are:
\begin{itemize}
\item \textbf{Emergent 3D part structure:} We show that pretrained structured-latent 3D generators inherently separate both visible and occluded regions of each part in their cross-attention, and systematically analyze where and when this capability emerges.
\item \textbf{Annotation-free part generation:} We propose PartKey, a controllable framework on a frozen generator that combines lightweight \emph{part probes} trained solely on procedural primitives for full-resolution segmentation, \emph{in-place part completion} that reuses the same frozen backbone, and 2D priors for granularity and interface control.
\item \textbf{State-of-the-art performance:} Without any 3D part annotations, our method surpasses part-supervised baselines on established benchmarks~\cite{fullpart,sampart3d} while preserving the frozen backbone's object-level fidelity and robustness to real-world photographs.
\end{itemize}

\section{Related Work}
\label{sec:related}

We build upon structured-latent image-to-3D generators~\cite{trellis,direct3ds2,trellis2}, adopting TRELLIS.2~\cite{trellis2} as our frozen backbone. Here, we focus on part-level 3D generation and defer a broader review of object-level 3D generation~\cite{lrm,instantmesh,3dshape2vecset,clay,hunyuan3d2} to the supplements.

\vspace{-3mm}
\paragraph{Part-level 3D generation.}
Existing approaches synthesize complete 3D parts either directly from an image or by decomposing a generated mesh. Feed-forward and autoregressive models generate parts jointly~\cite{partcrafter,partpacker}, sequentially~\cite{autopartgen}, via predicted 3D bounding boxes~\cite{omnipart,fullpart}, or through multi-view segmentation and reconstruction~\cite{partgen}. Decomposition methods split a whole shape from surface segments~\cite{holopart} or 3D boxes~\cite{xpart}, while UniPart~\cite{unipart} learns a joint geometry-segmentation latent. Closest to our approach, SCULPT~\cite{sculpt} attaches trained split predictors to TRELLIS.2 and KaiNinja~\cite{kaininja} fine-tunes it for part synthesis; recent and concurrent works further condition on 2D masks~\cite{sam3dpart,seg3dparts,flexpart} or specialized part latents~\cite{structparts,omnilatent}. Crucially, all of these methods train or fine-tune on 3D part datasets such as PartVerse~\cite{partverse} and PartVerse-XL~\cite{fullpart}, baking dataset-specific segmentation and connectivity conventions into their weights. In contrast, we generate parts directly from a frozen object generator via 2D mask attention, without any 3D part supervision.

\vspace{-3mm}
\paragraph{3D part segmentation and completion.}
Supervised segmentation methods learn from labeled 3D shapes~\cite{partfield,p3sam}, including SegviGen~\cite{segvigen}, which fine-tunes TRELLIS.2 for surface coloring. Zero- and few-shot approaches lift 2D masks from multi-view renders~\cite{samesh,part123}, distill 2D features into 3D backbones~\cite{sampart3d}, or query vision-language models~\cite{partslip}. Because these methods label only visible surfaces, the resulting parts remain open along internal seams; concurrent Point2Part~\cite{point2part} labels interiors as well, but still requires 3D part training data. Our probes instead classify every cell in the generator's 3D grid from single-view image and mask cues, and we go further by completing each part into a solid, self-contained mesh. While prior work completes shapes using frozen 3D generators~\cite{lascomp,inpaintslat} or primitive proxies~\cite{spaceflow}, we formulate in-place part completion by holding known surfaces fixed~\cite{repaint,voxhammer} while attending to a co-denoised full-object reference—achieving spatial alignment without fine-tuning like FullPart~\cite{fullpart}.

\vspace{-3mm}
\paragraph{Emergent structure in generative models.}
Pretrained diffusion and flow models encode rich internal structure: 2D attention maps link text to regions~\cite{prompt2prompt}, enable unsupervised segmentation~\cite{diffseg}, and establish cross-image correspondences~\cite{dift}. In 3D, generator features support shape correspondence and co-segmentation~\cite{hnsr}, and UniPart~\cite{unipart} observes part grouping in object-level self-attention. Closest to our analysis, Fuse3D~\cite{fuse3d} thresholds summed TRELLIS cross-attention over a user-marked region, while UMI3D~\cite{umi3d} routes TRELLIS.2 cells to their highest-attended reference view. We systematically analyze cross-attention across layers and timesteps for both visible and occluded regions, and train lightweight linear/local probes~\cite{alain2016probes} to extract high-resolution part labels. Unlike concurrent work that trains a lightweight decoder on TRELLIS.2's frozen autoencoder~\cite{funart}, our probes read both transformer attention and decoder features and train exclusively on simple procedural primitives~\cite{primitive3d,proceduralteachers}.

\section{Method}
\label{sec:method}

\begin{figure*}[t]
    \centering
    \includegraphics[width=0.85\linewidth]{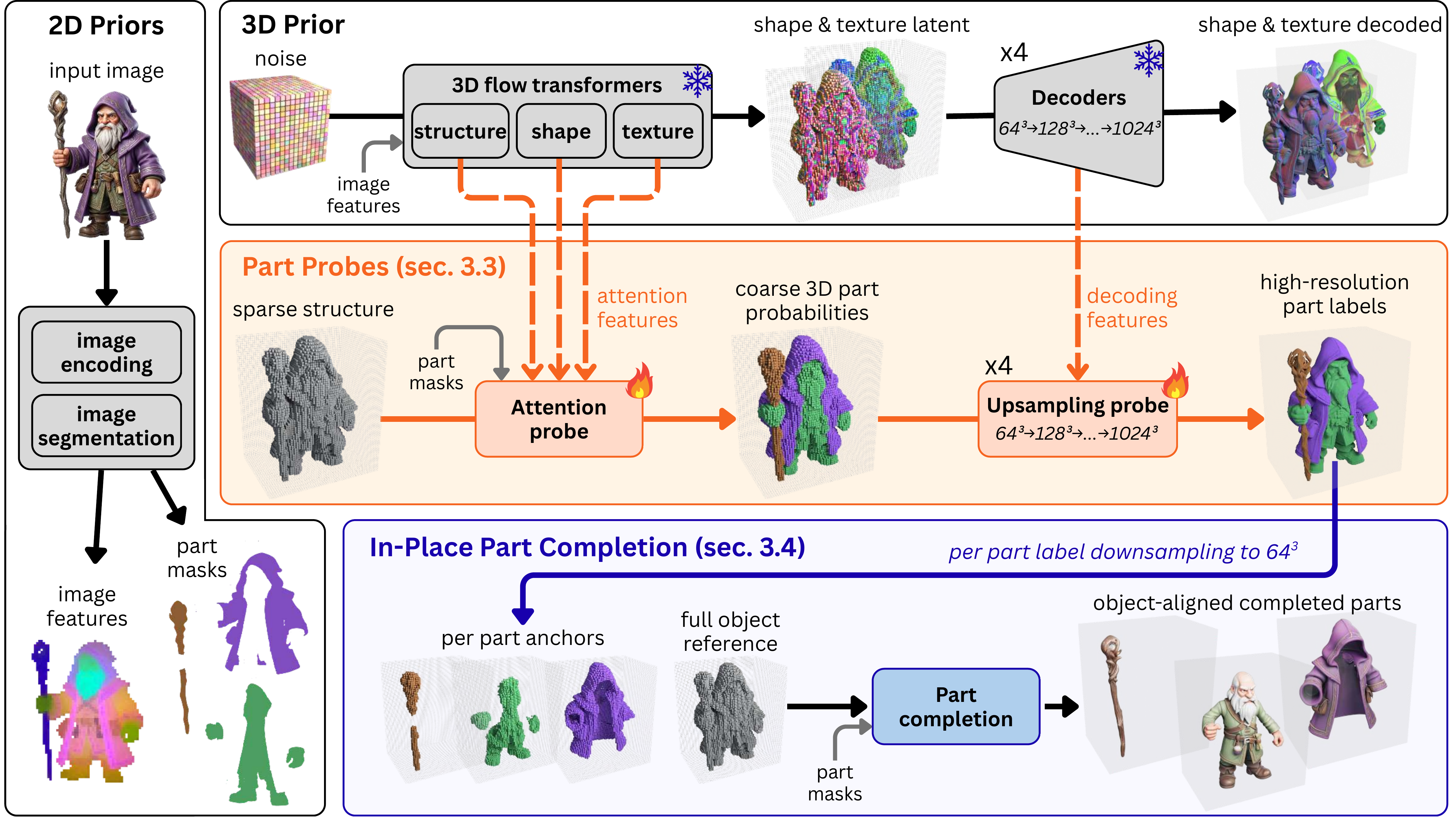}
    \caption{\textbf{Overview of PartKey.}
    \emph{Left:} Frozen 2D priors extract image features and 2D part masks.
    \emph{Top:} A standard pass of the frozen image-to-3D generator synthesizes the whole object.
    \emph{Middle:} During generation, the \textbf{attention probe} reads the generator's cross-attention alongside the 2D part masks to assign 3D cells to parts; the \textbf{upsampling probe} then adaptively refines and carries these assignments through the decoders up to $1024^3$ resolution (\cref{sec:probes}).
    \emph{Bottom:} The same frozen generator performs \textbf{in-place part completion} for each part, ensuring all parts emerge whole and aligned in 3D space (\cref{sec:completion}).
    }
    \label{fig:overview}
\end{figure*}

Given a single RGB image and a set of 2D part masks, we aim to unlock part-level 3D synthesis directly from a frozen whole-object generator, producing complete, spatially aligned 3D part assemblies without 3D part supervision (\cref{fig:overview}). We begin by showing that cross-attention in a pretrained structured-latent generator naturally separates both visible and occluded regions of each part during a single feed-forward pass (\cref{sec:emergent}). Building on this emergent compositional signal, PartKey proceeds in three steps: two lightweight \emph{part probes} distill internal attention and decoder features into crisp, full-resolution 3D part segments (\cref{sec:probes}); the same frozen generator performs \emph{in-place part completion} to reconstruct occluded interiors while maintaining global alignment (\cref{sec:completion}); and optional, connection-guided 2D image editing offers fine-grained control over how parts look and join.

\begin{figure}[t]
    \centering
    \IfFileExists{figures/emergent.pdf}{%
        \includegraphics[width=\linewidth]{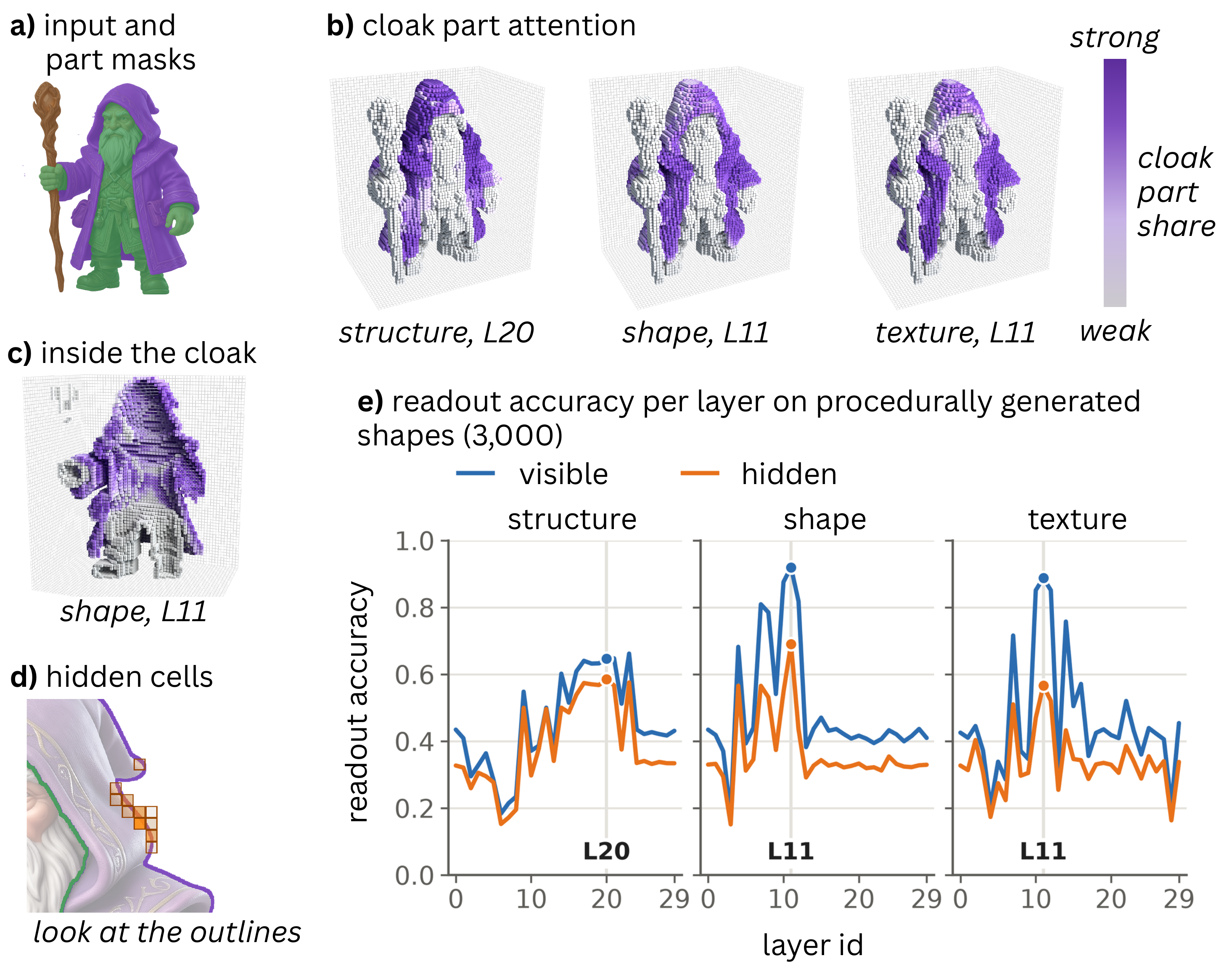}%
    }{%
        \fbox{\parbox[c][4cm][c]{0.95\linewidth}{\centering Placeholder: figures/emergent.pdf}}%
    }
    \caption{\textbf{Emergent part structure in cross-attention.}
    (a)~Input image and 2D part masks.
    (b)~Part attention on the cloak across representative layers of each stage.
    (c)~Cross-section with the front half removed: occluded interior cells inside the cloak also attend to the cloak mask.
    (d)~Hidden interior cells' attention concentrate along the cloak's 2D contour.
    (e)~Per-layer accuracy of the training-free readout on procedural assemblies.}
    \label{fig:emergent}
\end{figure}

\subsection{Part Cues from Cross-Attention Readouts}
\label{sec:emergent}

We ground our analysis in a frozen structured-latent image-to-3D generator, adopting TRELLIS.2~\cite{trellis2} as our primary backbone (with additional evaluations on TRELLIS~\cite{trellis} and Direct3D-S2~\cite{direct3ds2} in the supplements). Given an input RGB image $I \in \mathbb{R}^{H \times W \times 3}$ and a set of $K$ binary part masks $\{M_k \in \{0,1\}^{H \times W}\}_{k=1}^K$, a frozen DINOv3 encoder~\cite{dinov3} extracts patch-level \emph{image tokens} that condition 3D synthesis across three rectified-flow transformer stages.

Each stage denoises 3D tokens $x_t = (1-t)x_0 + t\epsilon$, with $\epsilon \sim \mathcal{N}(0,I)$, from pure noise ($t=1$) to a clean latent ($t=0$) via blocks alternating between 3D self-attention and cross-attention to the image tokens. Specifically, the \emph{structure stage} denoises a dense $16^3$ token grid and decodes it into a \emph{sparse structure} $\mathcal{V} \subset \{1,\dots,64\}^3$ of occupied cells. Operating with one token per cell $v \in \mathcal{V}$, the \emph{shape} and \emph{texture stages} sequentially predict per-cell shape and texture latents, which together with $\mathcal{V}$ constitute the object's \emph{structured latent}. Finally, sparse decoders progressively upsample this representation across four octree levels to $1024^3$ resolution to generate the textured 3D object.

\paragraph{Part attention and training-free 3D part readout.}
To test whether the generator groups 3D cells by part, we examine how its cross-attention layers associate each 3D token with the 2D part masks. In a given cross-attention layer, the 3D token at cell $v \in \mathcal{V}$ distributes attention over the set of image patches $P$. Let $A_{v,p}$ denote the head-averaged attention weight that cell $v$ assigns to patch $p \in P$, such that $\sum_{p \in P} A_{v,p} = 1$. For each part mask $M_k$, we quantify the affinity between cell $v$ and part $k$ by aggregating the attention falling within $M_k$:
\begin{equation}
    a_k(v) = \frac{1}{\sqrt{s_k}} \sum_{p \in P} c_k(p)\, A_{v,p},
    \label{eq:part_attention}
\end{equation}
where $c_k(p) \in [0, 1]$ denotes the fraction of patch $p$ covered by $M_k$. To counteract the bias of larger masks accumulating more attention simply due to their area, we normalize by the square root of the mask's relative patch coverage, $s_k = \frac{1}{|P|} \sum_{p \in P} c_k(p)$. Assigning each cell $v$ to $\arg\max_k a_k(v)$ yields a zero-parameter 3D part segmentation directly from the frozen backbone, which we call the \emph{training-free readout}.

Remarkably, this simple readout already recovers clean part decompositions (\cref{fig:emergent}a,b). More importantly, a 3D cell's cross-attention concentrates on its corresponding part mask not only for visible surfaces, but also for camera-occluded interior cells (\cref{fig:emergent}c). Evaluated on a benchmark of $3000$ procedurally generated shape assemblies at layer 11 of the shape stage, the training-free readout accurately labels $92.0\%$ of visible cells and $69.1\%$ of occluded cells. While visible cells can be explained by direct 2D-to-3D line-of-sight projection, we find that occluded cells infer their 3D extent by anchoring their attention onto 2D part contours and seams (\cref{fig:emergent}d): although part boundaries occupy only ${\sim}10\%$ of image patches, they attract $55\%$ of an occluded cell's top-attended patches.

Evaluating the training-free readout across all cross-attention layers of the three generation stages reveals that part selectivity concentrates in intermediate layers (\cref{fig:emergent}e). Specifically, accuracy peaks around layer 11 of the shape and texture stages, remains coarse in the $16^3$ structure stage, and tapers off in final layers as the network shifts focus to local surface detail. Crucially, this part grouping already emerges at the very first denoising step ($t = 1$), where the latent $x_1$ is pure Gaussian noise and each 3D token carries no shape information beyond its 3D positional embedding. Thus, emergent part structure stems directly from how the transformer's spatial positional geometry queries 2D image tokens, rather than from decoded 3D geometry. We therefore extract cross-attention features at a single step ($t = 1$) throughout our method.

Despite its strong global localization, the raw training-free readout operates at coarse grid resolution and blurs across part seams, leading to ambiguous boundaries and incomplete segments when used directly for part generation. These limitations motivate our lightweight \emph{part probes} to achieve crisp, full-resolution part segmentation.

\subsection{Part Probes}
\label{sec:probes}

\begin{figure*}[t]
    \centering
    \includegraphics[width=0.8\linewidth]{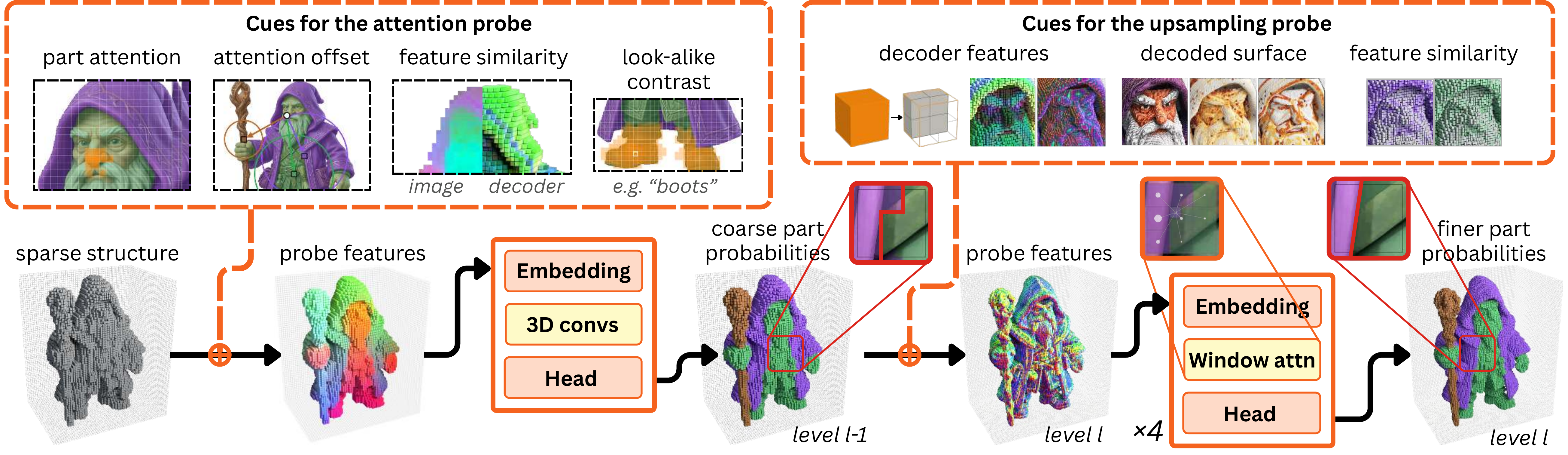}
    \caption{\textbf{Part probes.}
    \emph{Left (Attention probe):} For every occupied $64^3$ cell and each part, the probe extracts four cues from the frozen generator and 2D part masks.
    \emph{Right (Upsampling probe):} Across the four decoder hierarchy levels, each child cell attends over the $3^3$ neighborhood of its parent, guided by frozen decoder features, to refine the part probabilities from the level above.
    }
    \label{fig:part_probes}
\end{figure*}

To sharpen these coarse, blurred attention cues into a full-resolution 3D segmentation, we introduce two lightweight \emph{part probes} operating on top of the frozen generator (\cref{fig:overview}, middle; \cref{fig:part_probes}). First, the \emph{attention probe} aggregates multi-layer cross-attention and spatial context to classify each occupied cell $v \in \mathcal{V}$ on the coarse $64^3$ grid. Second, the \emph{upsampling probe} progressively refines and propagates these part assignments across the four decoder hierarchy levels up to $1024^3$ resolution.

\vspace{-3mm}
\paragraph{Attention probe.}
For each occupied cell $v \in \mathcal{V}$ and part $k$, the attention probe aggregates four cues into a feature vector $\phi_k(v)$ (\cref{fig:part_probes}):
(1)~\emph{multi-layer part attention}, collecting $a^\ell_k(v)$ from \cref{eq:part_attention} across $18$ informative cross-attention layers $\ell$;
(2)~\emph{attention offset} $\bar{u}_v - \bar{u}_k$, measuring the 2D displacement between cell $v$'s attention-weighted patch center $\bar{u}_v = \sum_{p \in P} A_{v,p}\, u_p$ (with $u_p$ the center of patch $p$) and the centroid $\bar{u}_k$ of mask $M_k$;
(3)~\emph{feature similarity}, combining the cosine similarity $\cos(\bar{f}_v, \bar{f}_k)$ between cell $v$'s attended DINOv3 feature $\bar{f}_v = \sum_{p \in P} A_{v,p}\, f_p$ and mask $M_k$'s mean feature $\bar{f}_k$, alongside the analogous similarity in 3D decoder features; and
(4)~\emph{look-alike contrast} $\log a_k(v) - \log a_{k'}(v)$ against the most visually similar competing part $k' = \arg\max_{j \neq k} \cos(\bar{f}_k, \bar{f}_j)$, which disambiguates symmetric or repeated structures.

A compact network $f_\theta$ embeds each $\phi_k(v)$ and applies dilated 3D convolutions across the sparse grid to predict the assignment probability $p_k(v)$:
\begin{equation}
    p_k(v) = \operatorname{softmax}_k \, f_\theta\big(\{\phi_k(u)\}_{u \in \mathcal{N}(v)}\big),
    \label{eq:attention_probe}
\end{equation}%
where $\mathcal{N}(v)$ denotes a $33^3$-cell spatial receptive field and the softmax includes an additional \emph{none} class for unmasked regions. By processing each part with shared weights and exchanging cross-part context exclusively through mean- and max-pooling over $k$, $f_\theta$ is permutation-equivariant and generalizes to any number of parts $K$ at inference time.

\vspace{-3mm}
\paragraph{Upsampling probe.}
Because the shape and texture decoders subdivide each occupied $64^3$ cell across four octree levels to reach $1024^3$, freezing part labels at $64^3$ would leave $16$-voxel staircase artifacts at full resolution. Instead, the upsampling probe progressively refines part assignments alongside the decoded geometry, one hierarchy level at a time (\cref{fig:part_probes}).

At each decoder level, every child cell $c$ extracts three cues from the frozen decoders:
(1)~local \emph{decoder features} at that level, and
(2)~statistics of the \emph{decoded surface geometry} and color within $c$—which are projected together into a cell embedding $e_c$—as well as
(3)~\emph{feature similarity} $\cos(e_c, \bar{e}_k)$ between $e_c$ and the mean embedding $\bar{e}_k$ of parent-level cells assigned to part $k$.
Guided by these cues, cell $c$ applies local cross-attention with relative 3D positional embeddings over its parent's $3^3$ neighborhood $\mathcal{W}(c)$ to obtain weights $\alpha_{c,u}$ and aggregate coarse probabilities $\tilde{p}_k(c) = \sum_{u \in \mathcal{W}(c)} \alpha_{c,u}\, p_k(u)$. A shared prediction head $g_\psi$ then refines these estimates to current level's probabilities:
\begin{equation}
    p_k(c) = \operatorname{softmax}_k\; g_\psi\big(\tilde{p}_k(c),\, \cos(e_c, \bar{e}_k),\, e_c\big).
    \label{eq:upsampling_probe}
\end{equation}%
For efficiency, child cells whose parent neighborhood $\mathcal{W}(c)$ belongs uniformly to a single part bypass refinement and inherit their parent's probabilities directly. At the final $1024^3$ resolution, each cell is assigned to $\arg\max_k p_k(c)$.

\vspace{-3mm}
\paragraph{Training on procedural primitives.}
Because both probes rely strictly on local geometric and attention cues rather than semantic object recognition, they train exclusively on $3000$ procedurally generated assemblies of geometric primitives with randomized deformations, contacts, symmetries, and materials—requiring zero real 3D part annotations. Containing just $112\text{K}$ and $51\text{K}$ parameters ($0.004\%$ of the generator), the attention and upsampling probes train in $30$ and $15$ minutes on a single GPU, respectively (see supplements for data generation and training details).

\subsection{In-Place Part Completion}
\label{sec:completion}

\begin{figure}[t]
    \centering
    \figph{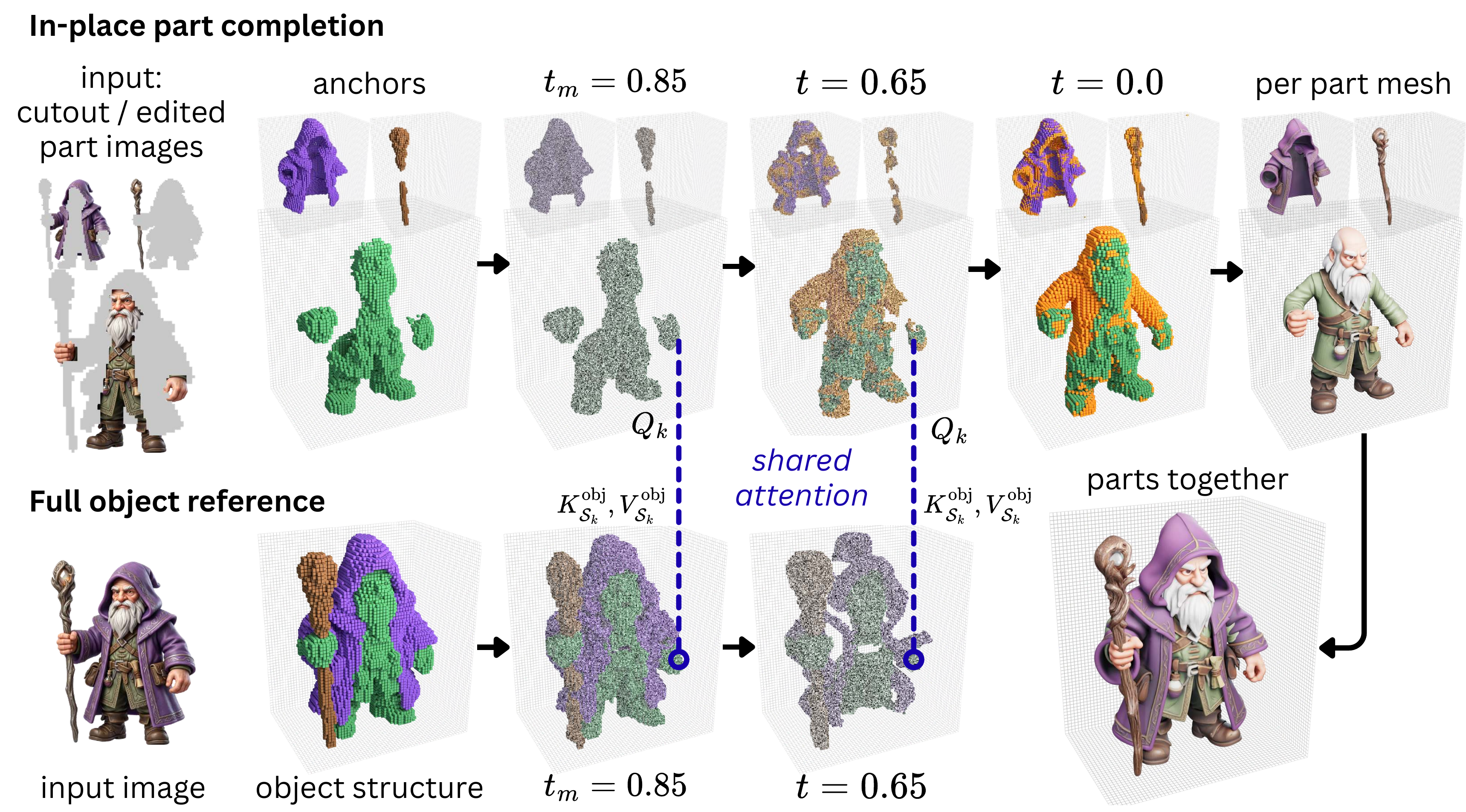}{\linewidth}{5.5cm}
    \caption{\textbf{In-place part completion.}
    \emph{Top:} Each part $k$ is initialized in its normalized frame from its segmented surface cells (\emph{anchors}), forward-noised to $t_m = 0.85$, and denoised with occluding image tokens dropped (gray) to synthesize missing internal geometry (orange at $t = 0.0$).
    \emph{Bottom:} A co-denoised \emph{object reference} shares keys $K^{\mathrm{obj}}_{\mathcal{S}_k}$ and values $V^{\mathrm{obj}}_{\mathcal{S}_k}$ at synchronized timesteps $t$ via context-aware reference self-attention so all parts emerge whole and aligned in global space.}
    \label{fig:completion}
\end{figure}

While the part probes accurately segment the generated object, each isolated part remains open along internal cuts where it meets adjacent parts. We address this with training-free \emph{in-place part completion}, using the frozen generator to synthesize each segmented part as a complete, self-contained shape within the spatial context of the full object (\cref{fig:completion}).

\vspace{-3mm}
\paragraph{Context-aware self-attention with the object reference.}
To allocate full grid resolution to small or thin components, we complete each part $k$ inside its own uniformly scaled bounding box. To preserve global inter-part alignment, we introduce \emph{context-aware reference self-attention}, which guides part synthesis via a live, co-denoised pass of the full object. Specifically, we re-sample the full object in the same batch from the original initial noise (the \emph{object reference}) so both the part and full object evolve along synchronized flow timesteps $t$. In every self-attention layer across the structure, shape, and texture stages, we augment part $k$'s keys and values with those of the object reference restricted to the cells $\mathcal{S}_k \subset \mathcal{V}$ segmented as part $k$:
\begin{equation}
    \tilde{K}_k = \big[\, K_k \,;\, K^{\mathrm{obj}}_{\mathcal{S}_k} \,\big], \qquad
    \tilde{V}_k = \big[\, V_k \,;\, V^{\mathrm{obj}}_{\mathcal{S}_k} \,\big],
    \label{eq:shared_attention}
\end{equation}%
where the 3D positional embeddings of reference tokens in $\mathcal{S}_k$ are mapped from global object coordinates into part $k$'s normalized frame. Applying a single softmax over $\tilde{K}_k$ lets part $k$ softly inherit visible geometry and appearance from the object reference while freely synthesizing occluded interiors, whereas the object reference attends solely to itself.

\begin{table*}[t!]
\centering
\small
\setlength{\tabcolsep}{4pt}
\caption{Part-level 3D generation on PartVerse-XL and PartObjaverse-Tiny.
Ours is the only part-level method trained without 3D part annotations.
$^{*}$~Image-only input, without part masks. \na~Not applicable.
Best in \textbf{bold}, second \underline{underlined}.}
\label{tab:main}
\begin{tabular}{@{}lc ccccc cccc@{}}
\toprule
& & \multicolumn{5}{c}{Parts} & \multicolumn{4}{c}{Object} \\
\cmidrule(lr){3-7} \cmidrule(l){8-11}
Method & \shortstack{3D part\\annotations}
& CD$\downarrow$ & F$\uparrow$ & Surf.\,IoU$\uparrow$ & LPIPS$\downarrow$ & CLIP$\uparrow$
& CD$\downarrow$ & F$\uparrow$ & LPIPS$\downarrow$ & CLIP$\uparrow$ \\
\midrule

\multicolumn{11}{@{}l}{\textit{PartVerse-XL test set (100 objects)}} \\
PartCrafter$^{*}$~\cite{partcrafter}                 & \cmark & 210.3 & 0.318 & 0.184 & \noapp & 70.3 & 0.759 & \noapp \\
PartPacker$^{*}$~\cite{partpacker}                   & \cmark & 149.7 & 0.385 & 0.236 & \noapp & 40.1 & 0.908 & \noapp \\
TRELLIS.2 + P3-SAM + X-Part$^{*}$~\cite{xpart}       & \cmark & 84.0 & 0.701 & 0.392 & \noapp & 31.3 & 0.941 & \noapp \\
TRELLIS.2 + P3-SAM + HoloPart$^{*}$~\cite{holopart}  & \cmark & 91.3 & 0.676 & 0.400 & \noapp & 36.6 & 0.920 & \noapp \\
\addlinespace[2pt]
TRELLIS.2 + SegviGen~\cite{segvigen}                 & \cmark & 87.7 & 0.709 & \underline{0.479} & \noapp & \underline{31.2} & \textbf{0.942} & \noapp \\
AutoPartGen~\cite{autopartgen}                       & \cmark & 99.7 & 0.646 & 0.449 & \noapp & 44.5 & 0.888 & \noapp \\
OmniPart + FullPart~\cite{fullpart}                  & \cmark & 87.2 & 0.666 & 0.408 & 0.285 & \underline{0.788} & 46.0 & 0.875 & 0.114 & 0.864 \\
OmniPart~\cite{omnipart}                             & \cmark & \underline{77.0} & \underline{0.710} & 0.467 & \underline{0.273} & 0.786 & 35.3 & 0.917 & \underline{0.099} & \underline{0.871} \\
\midrule
Ours                                                 & \xmark & \textbf{56.0} & \textbf{0.800} & \textbf{0.556} & \textbf{0.245} & \textbf{0.803} & \textbf{30.9} & \underline{0.941} & \textbf{0.087} & \textbf{0.902} \\

\midrule
\multicolumn{11}{@{}l}{\textit{PartObjaverse-Tiny (200 objects)}} \\
PartCrafter$^{*}$~\cite{partcrafter}                 & \cmark & 239.7 & 0.295 & 0.172 & \noapp & 71.4 & 0.760 & \noapp \\
PartPacker$^{*}$~\cite{partpacker}                   & \cmark & 157.4 & 0.369 & 0.222 & \noapp & 42.1 & 0.905 & \noapp \\
TRELLIS.2 + P3-SAM + X-Part$^{*}$~\cite{xpart}       & \cmark & 112.1 & 0.621 & 0.335 & \noapp & 35.7 & 0.930 & \noapp \\
TRELLIS.2 + P3-SAM + HoloPart$^{*}$~\cite{holopart}  & \cmark & 120.6 & 0.598 & 0.344 & \noapp & 44.6 & 0.898 & \noapp \\
\addlinespace[2pt]
TRELLIS.2 + SegviGen~\cite{segvigen}                 & \cmark & 101.2 & \underline{0.679} & \underline{0.441} & \noapp & \textbf{33.8} & \textbf{0.935} & \noapp \\
AutoPartGen~\cite{autopartgen}                       & \cmark & 112.0 & 0.605 & 0.398 & \noapp & 48.0 & 0.876 & \noapp \\
OmniPart + FullPart~\cite{fullpart}                  & \cmark & 96.1 & 0.623 & 0.366 & 0.289 & 0.780 & 47.3 & 0.866 & 0.128 & 0.852 \\
OmniPart~\cite{omnipart}                             & \cmark & \underline{82.4} & 0.673 & 0.433 & \underline{0.270} & \underline{0.784} & 35.5 & 0.917 & \underline{0.112} & \underline{0.858} \\
\midrule
Ours                                                 & \xmark & \textbf{77.8} & \textbf{0.739} & \textbf{0.498} & \textbf{0.236} & \textbf{0.795} & \underline{34.8} & \underline{0.932} & \textbf{0.098} & \textbf{0.887} \\
\bottomrule
\end{tabular}
\end{table*}

\begin{table}[t]
\centering
\setlength{\tabcolsep}{3pt}
\caption{Pipeline ablation, adding one component at a time.
}
\label{tab:ablation}
\begin{tabular}{@{}lccccc@{}}
\toprule
& \multicolumn{3}{c}{PartVerse-XL} & \multicolumn{2}{c}{Wild samples} \\
\cmidrule(lr){2-4} \cmidrule(l){5-6}
Variant & CD$\downarrow$ & F$\uparrow$ & Surf.\,IoU$\uparrow$ & GPTEval3D$\uparrow$ & \\
\midrule
Part readout   & 60.4 & 0.794 & 0.550 & 1000 & \\
+ attention probe       & 56.5 & 0.798 & \underline{0.562} &1023& \\
+ upsampling probe      & \textbf{55.8} & \textbf{0.800} & \textbf{0.569} & \underline{1032} & \\
+ completion            & \underline{56.0} & \textbf{0.800} & 0.556 & \textbf{1114} & \\
\bottomrule
\end{tabular}

\end{table}

\begin{figure*}[t]
\centering

\includegraphics[width=0.9\textwidth]{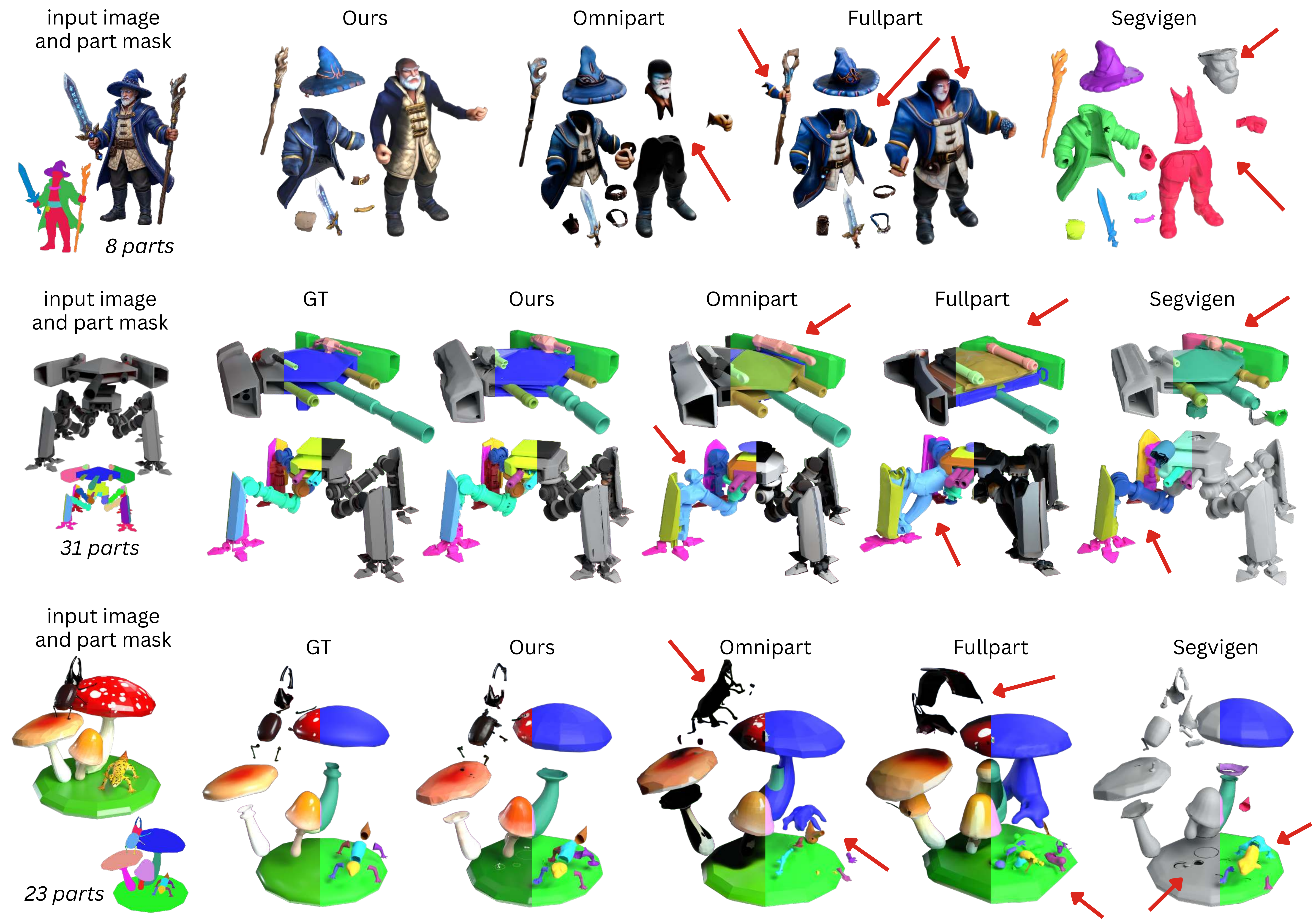}
\caption{\textbf{Qualitative comparison} on in-the-wild inputs (top), PartVerse-XL (middle), PartObjaverse-Tiny (bottom).
For each method, we show the assembled object alongside its separated or color-coded parts; red arrows highlight artifacts and incomplete regions.
}
\label{fig:qualitative}
\end{figure*}

\vspace{-3mm}
\paragraph{Known shape and texture preservation.}
To retain the part's visible surface while hallucinating occluded regions, we drop DINOv3 tokens overlapping other parts and initialize coarse structure generation from the segmented surface cells (\emph{anchors}) via SDEdit~\cite{sdedit}: we encode these anchors into a clean structure latent $z_k$, forward-noise it to $t_m = 0.85$, and denoise from $t_m$ to $t = 0$. In the subsequent shape and texture stages, the known surface acts as a hard constraint~\cite{repaint,voxhammer}: after each step $t$, we reset latents on known surface cells to their forward-noised ground truth $(1-t)z_k + t\epsilon$, while letting newly generated cells evolve freely to seal internal boundaries. We enforce this reset during an initial coarse pass of the shape stage before releasing it in a final refinement pass, and hold texture latents throughout all steps. Finally, inverting each part's bounding-box normalization maps all completed parts back into global space as a coherent, pre-assembled object.

\subsection{Control and Connectivity}
\label{control}
Our method allows users to gain full control over both part decomposition and hidden interface geometry purely through 2D priors (\cref{fig:overview}, left). First, since our part probes lift arbitrary 2D partitions onto the 3D surface using local geometric and attention cues (\cref{sec:probes}), any mask set $\{M_k\}_{k=1}^K$ transfers directly to 3D—enabling coarse-to-fine granularity, functional groupings, or texture-based splits without retraining. Second and more importantly, users can explicitly specify hidden contact geometry by conditioning part completion on an instruction-edited 2D part image $I_k$ (see \cref{fig:completion} input). Such image reveals the isolated part and its desired interface (e.g., a flat cap, hollow shell, or threaded joint). Encoded with all foreground DINOv3 tokens intact and guided by our SDEdit initialization and object reference (\cref{eq:shared_attention}), $I_k$ lifts the edited internal structure into 3D while preserving exact alignment on visible surfaces.

\section{Experiments}
\label{sec:experiments}
\label{sec:setup}

\paragraph{Datasets and metrics.}
We evaluate PartKey on two benchmarks with ground-truth 3D part decompositions: the test split of PartVerse-XL~\cite{fullpart} ($100$ objects) and PartObjaverse-Tiny~\cite{sampart3d} ($200$ objects). We assess both geometry and appearance at the individual part level as well as the whole-object level (computed as the union of all predicted parts). Geometric accuracy is measured via Chamfer distance ($\text{CD} \times 10^{3}$), F-score at threshold $\tau = 0.05$ ($\text{F}$), and surface IoU ($\text{Surf.\ IoU}$), which quantifies surface segmentation accuracy across parts. Visual appearance is evaluated by rendering both the assembled object and each isolated part from ground-truth viewpoints and computing LPIPS and CLIP similarity~\cite{clip}. Complete evaluation protocols and additional metrics are detailed in the supplements.

\subsection{Main Results}
\label{sec:main_results}

We benchmark our approach against eight part-level 3D generation baselines—all trained with 3D part supervision—evaluated using their official implementations and default configurations (\Cref{tab:main}). To ensure a fair comparison, all results reported for our method use only the input image and 2D part masks, without optional image editing. Despite requiring no 3D part supervision, PartKey achieves state-of-the-art part geometry and appearance across every metric on both benchmarks. On PartVerse-XL, it reduces part CD by $27.3\%$ relative to the strongest baseline ($77.0 \rightarrow 56.0$) and improves surface IoU from $0.479$ to $0.556$; similarly, on PartObjaverse-Tiny, it improves part CD from $82.4$ to $77.8$ and surface IoU from $0.441$ to $0.498$. At the whole-object level, assembling our completed parts achieves the geometric fidelity comparable to methods with underlying mesh intact (SegviGen~\cite{segvigen}, X-Part~\cite{xpart}). Our method also achieves the highest visual scores among all textured approaches.

Qualitative comparisons are shown in \Cref{fig:qualitative},  illustrating our cleaner part boundaries and complete interior geometry.
\Cref{fig:teaser} (three robots) show the same object decomposed with masks at different granularities, which requires no change to the method.
\Cref{fig:teaser} (three bottles) shows the same part completed without editing and with two different edited part images, which changes how the part meets its neighbour while the object stays in place.
More examples are in the supplementary material.

\subsection{Ablation Studies}
\label{sec:ablations}

\Cref{tab:ablation} evaluates the incremental contribution of each component in our pipeline on PartVerse-XL. Remarkably, the zero-parameter \emph{training-free readout} (\cref{sec:emergent}) already surpasses every part-supervised baseline in \Cref{tab:main} in part Chamfer distance ($60.4$ vs.\ $77.0$), confirming the strength of emergent part grouping in the frozen backbone. Adding the \emph{attention probe} improves every metric, and adding the \emph{upsampling probe} refines part boundaries, boosting surface IoU and further lowering CD.

However, we note that adding completion does not improve the geometric metrics because the ground truth in PartVerse-XL is sometimes incomplete, and because the completed parts could differ from the ground truth even when they look plausible.
For example, when part completion synthesizes occluded interior surfaces,  many plausible interior caps or joints can match the same visible surface, which is not well measured by
reference-based metrics against a single ground-truth mesh.
To assess perceptual completeness, we evaluate $15$ in-the-wild objects using GPTEval3D~\cite{gpteval3d}. Here, part completion yields our largest single gain, confirming a substantial improvement in standalone part quality.

\paragraph{Limitations and future work.}
Because our pipeline operates on top of a frozen generator, occasional geometric or texture artifacts from the base model carry over—though our probes can be retrained to benefit directly from stronger future backbones. In addition, parts that are completely occluded in the input view lack 2D mask cues and currently require multi-view or interactive image editing to specify. Extending our method to compositional 3D scene generation is a promising direction for future work.

\section{Conclusion}
\label{sec:conclusion}

This paper shows that pretrained object-level 3D generators already encode rich part-level structure, naturally separating both visible and occluded regions through their cross-attention layers. Leveraging this emergent representation, PartKey unlocks annotation-free, controllable 3D part synthesis from a frozen backbone: lightweight part probes trained solely on procedural primitives segment the generated shape up to full resolution, while in-place part completion reuses the same frozen generator to reconstruct missing interiors within the spatial context of the full object. PartKey outperforms part-supervised baselines on two benchmarks while preserving the backbone's open-world generalization and offering fine-grained control over part granularity via 2D priors.

\newpage

{
    \small
    \bibliographystyle{ieeenat_fullname}
    \bibliography{main}
}

\raggedbottom
\renewcommand{\topfraction}{0.9}
\renewcommand{\dbltopfraction}{0.9}
\renewcommand{\textfraction}{0.07}
\renewcommand{\floatpagefraction}{0.55}
\renewcommand{\dblfloatpagefraction}{0.55}
\setcounter{dbltopnumber}{2}

\clearpage
\setcounter{section}{0}
\setcounter{figure}{0}
\setcounter{table}{0}
\renewcommand{\thesection}{\Alph{section}}
\renewcommand{\thefigure}{S\arabic{figure}}
\renewcommand{\thetable}{S\arabic{table}}

\maketitlesupplementary

\startcontents[supp]
\printcontents[supp]{l}{1}{\section*{Contents}\setcounter{tocdepth}{2}}

\section{Extended Visual Results}
\label{sec:visual_results}

\subsection{Video Results}
\label{sec:video}

The accompanying supplementary video presents a step-by-step visual walkthrough of our framework: (1)~emergent part-level cross-attention inside the frozen generator across visible surfaces and occluded contours, (2)~boundary refinement from $64^3$ to $1024^3$ with our lightweight attention and upsampling probes, and (3)~training-free in-place part completion in global context.
It further includes $360^{\circ}$ assembled and exploded comparisons against part-supervised baselines, open-world decompositions, coarse-to-fine 2D mask granularity control, and interactive 2D-edited hidden interiors on a closed carrying case.

\subsection{Additional Qualitative Comparisons}
\label{sec:vis_baselines}

\begin{figure*}[p]
    \centering
    \IfFileExists{figures/suppl/showcase_figure.pdf}{%
        \includegraphics[width=0.95\linewidth]{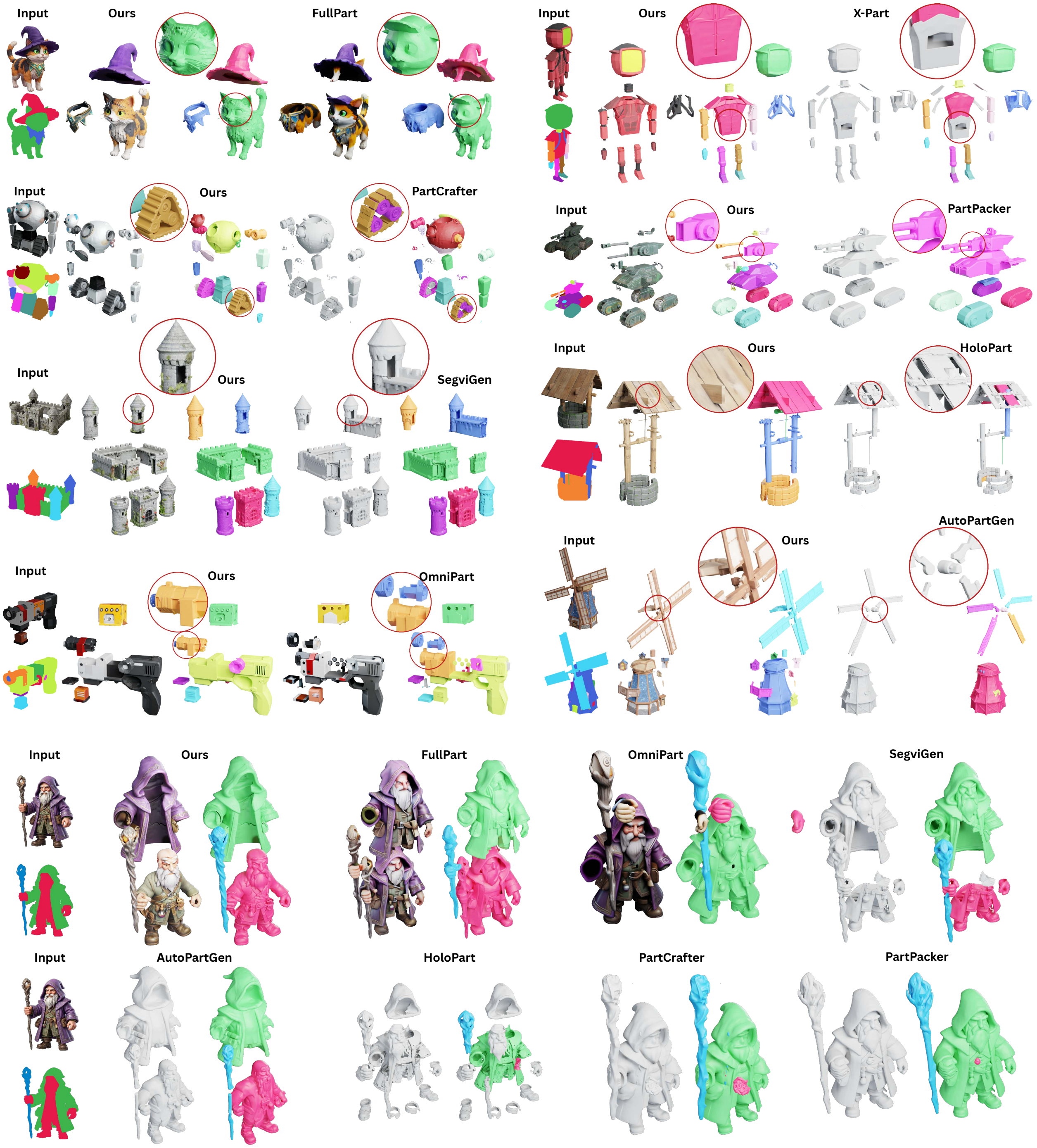}%
    }{%
        \fbox{\parbox[c][5.5cm][c]{0.95\linewidth}{\centering Placeholder: figures/suppl/showcase\_figure.pdf}}%
    }
    \caption{\textbf{Additional qualitative comparisons.}
    Assembled objects, exploded/color-coded parts, and zoomed-in detail crops comparing \textbf{Ours} against OmniPart~\cite{omnipart}, OmniPart\,+\,FullPart~\cite{fullpart}, SegviGen~\cite{segvigen}, AutoPartGen~\cite{autopartgen}, X-Part~\cite{xpart}, HoloPart~\cite{holopart}, PartPacker~\cite{partpacker}, and PartCrafter~\cite{partcrafter}.
    Our annotation-free framework produces cleaner seams, more complete interiors, and higher visual fidelity than part-supervised baselines.}
    \label{fig:vis_comparisons}
\end{figure*}

Figure~\ref{fig:vis_comparisons} extends Main Paper Fig.~6 with additional samples comparing our method against textured baselines (OmniPart~\cite{omnipart}, OmniPart\,+\,FullPart~\cite{fullpart}) and geometry-only baselines (SegviGen~\cite{segvigen}, AutoPartGen~\cite{autopartgen}, X-Part~\cite{xpart}, HoloPart~\cite{holopart}, PartPacker~\cite{partpacker}, PartCrafter~\cite{partcrafter}).

Across complex multi-part assemblies, our method exhibits three consistent advantages:
\begin{itemize}
    \item \textbf{Clean part boundaries:} Our upsampling probe resolves crisp seams at $1024^3$ resolution without the blocky transitions or label bleeding seen in coarse-grid or surface-coloring baselines.
    \item \textbf{Complete, aligned interiors:} In-place completion seals occluded contact surfaces into complete, self-contained parts while preserving exact global alignment when reassembled.
    \item \textbf{Preserved object fidelity:} Keeping TRELLIS.2 frozen retains fine geometric detail and coherent PBR textures on both visible exteriors and newly synthesized interiors.
\end{itemize}

\subsection{Control Analysis}
\label{sec:control_analysis}

Because our 3D generator remains strictly frozen and our part probes learn only local, category-agnostic boundary refinement, users can control both \emph{how} an object is partitioned and \emph{how} hidden part interfaces are reconstructed purely through 2D priors on the input image (Main Paper, Sec.~3.4 and Fig.~1).

\begin{figure}[tbp]
    \centering
    \IfFileExists{figures/suppl/control_masks.pdf}{%
        \includegraphics[width=\linewidth]{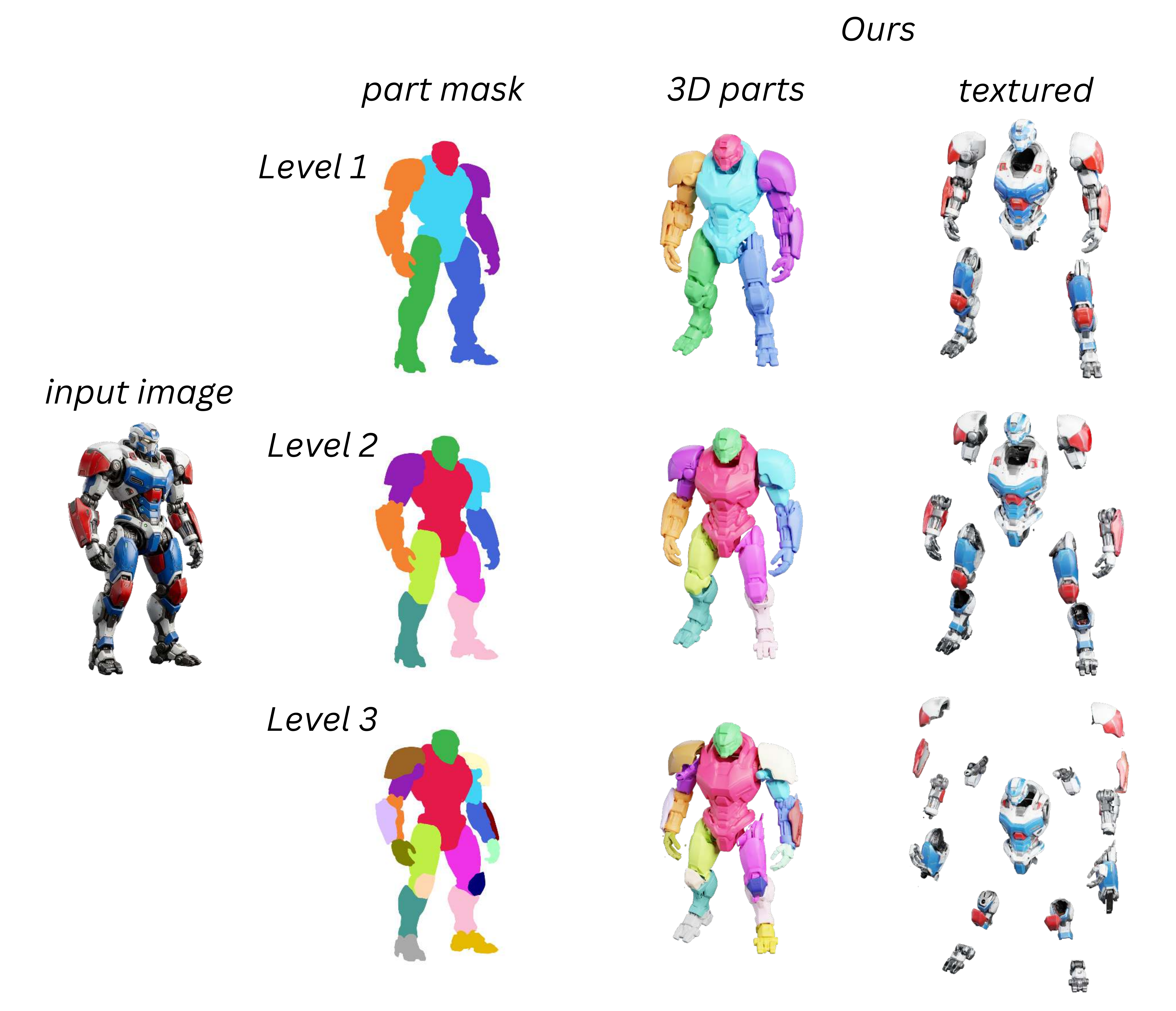}%
    }{%
        \fbox{\parbox[c][4.5cm][c]{0.95\linewidth}{\centering Placeholder: figures/suppl/control\_masks.pdf}}%
    }
    \caption{\textbf{2D mask granularity control.}
    Decomposing the same input object at multiple granularities (Levels 1--3: 6, 10, and 20 parts, coarse to fine) using different 2D mask sets $\{M_k\}$ without retraining.}
    \label{fig:ctrl_masks}
\end{figure}

\paragraph{2D Mask Granularity Control.}
Part-supervised models bake the segmentation conventions of their training datasets (e.g., PartVerse-XL~\cite{fullpart}) into their weights.
In contrast, our part probes are trained exclusively on category-agnostic procedural primitives and rely strictly on local cross-attention and decoder cues.
Consequently, any valid 2D partition $\{M_k\}_{k=1}^{K}$ transfers directly to 3D without retraining---supporting coarse-to-fine hierarchical splits, functional groupings, or purely appearance-driven partitions on the exact same generated object (Fig.~\ref{fig:ctrl_masks}).

\begin{figure*}[tp]
    \centering
    \IfFileExists{figures/suppl/control_editing.pdf}{%
        \includegraphics[width=0.92\linewidth]{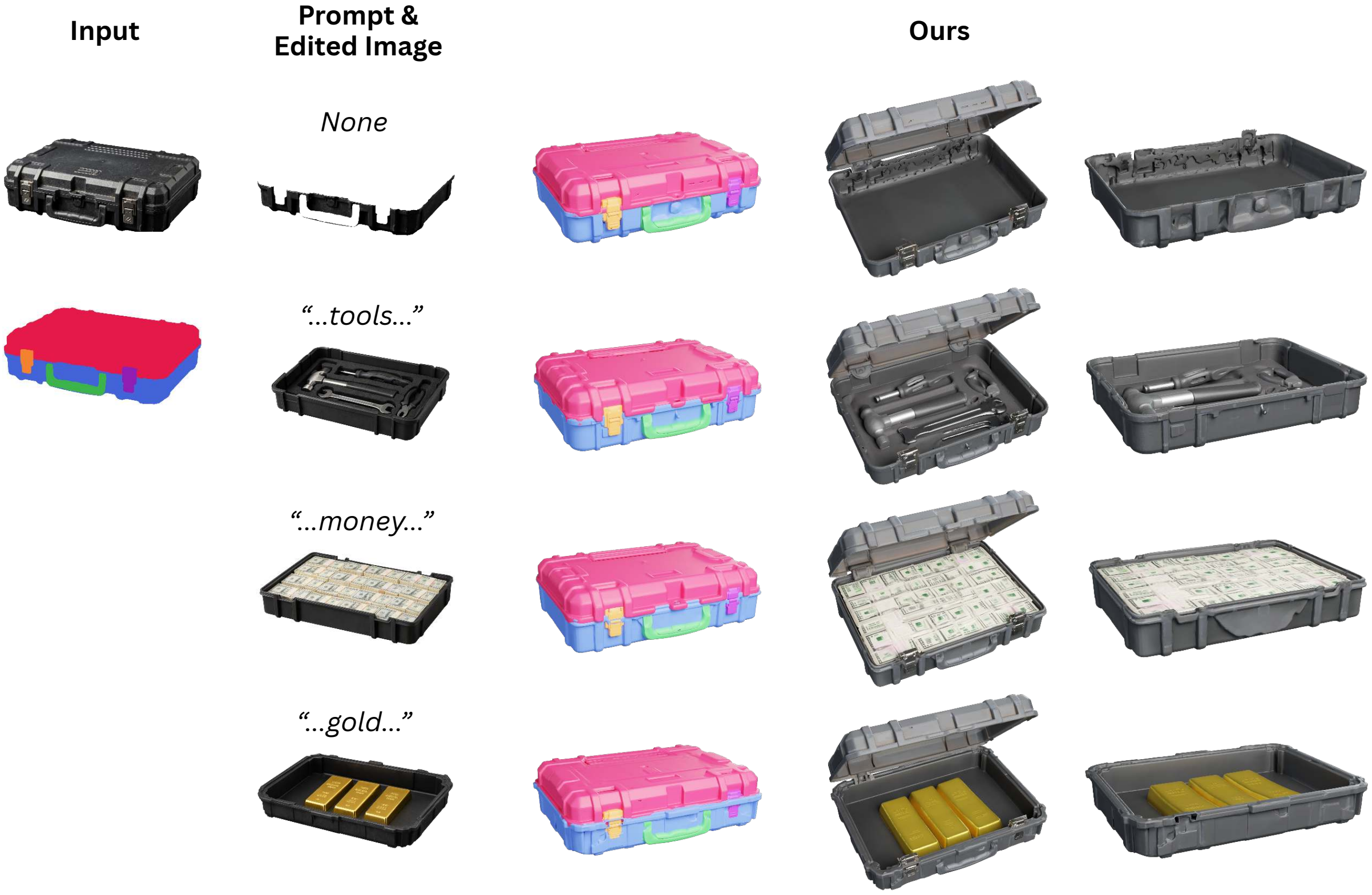}%
    }{%
        \fbox{\parbox[c][5cm][c]{0.95\linewidth}{\centering Placeholder: figures/suppl/control\_editing.pdf}}%
    }
    \caption{\textbf{Controlling hidden interiors via 2D image editing.}
    Starting from a single photo of a closed carrying case and 5-part 2D masks (\emph{Input}), default completion from the unedited bottom-part cut-out (\emph{None}, with the occluding lid, handle, and latches masked out) synthesizes a clean, empty tray.
    Conditioning completion on instruction-edited 2D part images $I_k$ specifying tools, banknotes, or gold ingots (\emph{Prompt \& Edited Image}) lifts each custom interior into 3D geometry and texture (\emph{Ours}: assembled part labels, hinged-open view, and isolated bottom tray) while keeping the closed exterior aligned in global space.}
    \label{fig:ctrl_editing}
\end{figure*}

\paragraph{2D Image-Editing Control for Hidden Interiors and Interfaces.}
In single-view part generation, occluded internal geometry and contact interfaces are fundamentally ambiguous---ranging from unseen container interiors (Fig.~\ref{fig:ctrl_editing}) to flat caps, hollow shells, or threaded joints between touching parts (Main Paper, Fig.~1).
While default in-place completion (Main Paper, Sec.~3.3) drops DINOv3 tokens overlapping other parts so the generator synthesizes a clean, plausible interior, users can explicitly specify hidden structures by conditioning on an instruction-edited 2D image $I_k$ of the isolated part (Fig.~\ref{fig:ctrl_editing}):
\begin{enumerate}
    \item \textbf{2D part editing:} Starting from the input image or masked part cut-out, we use Qwen-Image-2.1~\cite{qwenimage} (\texttt{QwenImage21Pipeline}; 30 steps, 1328\,px, no CFG) with a short prompt naming the object, the occluding parts to remove, and the desired revealed interior or contact geometry in the original pose and scale.
    \item \textbf{Conditioned in-place completion:} We encode $I_k$ with the frozen DINOv3 encoder and pass \emph{all foreground tokens intact}---disabling occluder token dropping---so the generator reads the newly revealed interior cues (when removed occluders span above or across the edited part, its normalization box encloses their union so newly added contents fit inside the grid).
    \item \textbf{Global alignment preservation:} Guided by surface-band anchor initialization (Sec.~\ref{sec:impl_details}), known-surface preservation on visible exteriors, and context-aware reference self-attention (Main Paper, Eq.~4), completion lifts the edited 2D structure into 3D while keeping visible surfaces aligned with the surrounding parts.
\end{enumerate}

\subsection{Open-World Generalization Gallery}
\label{sec:vis_gallery}

\begin{figure*}[tp]
    \centering
    \IfFileExists{figures/suppl/vis_gallery.pdf}{%
        \includegraphics[width=\linewidth]{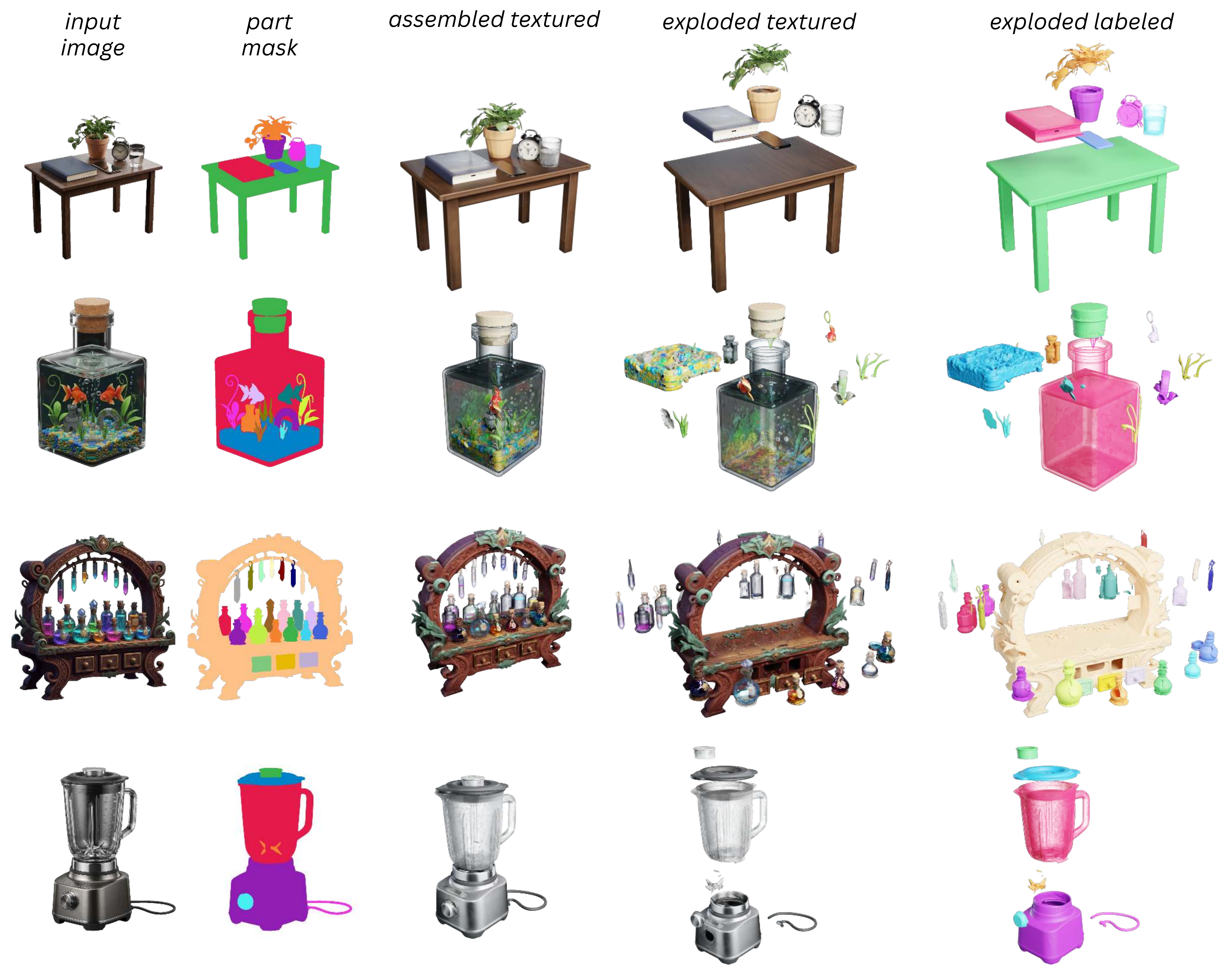}%
    }{%
        \fbox{\parbox[c][5.5cm][c]{0.95\linewidth}{\centering Placeholder: figures/suppl/vis\_gallery.pdf}}%
    }
    \caption{\textbf{Open-world generalization gallery.}
    Decomposed, textured 3D part assemblies generated from real photographs and synthetic images, including specular, metallic, and transparent objects.}
    \label{fig:vis_gallery}
\end{figure*}

Because our 3D backbone remains unmodified, our method inherits TRELLIS.2's open-world generalization and PBR material synthesis on real photographs and complex materials.
For all in-the-wild results in the main paper and supplementary material, 2D part masks $\{M_k\}_{k=1}^{K}$ are obtained with SAM3~\cite{sam3} (\texttt{facebook/sam3} checkpoint), prompted per part with short noun phrases (e.g., ``lens'', ``hot shoe'', ``strap lug'') or point clicks, keeping the highest-scoring detections above confidence $0.3$ and cleaning small holes and islands (Sec.~\ref{sec:impl_details}).
Figure~\ref{fig:vis_gallery} showcases decomposed objects featuring specular, metallic, and transparent components---such as the glass fish-tank bottle, potion cabinet, and glass-and-metal blender---preserving clean part separation and coherent materials across assembled and exploded views.

\section{Extended Ablations}
\label{sec:extended_ablations}

\subsection{Visual Pipeline Progression}
\label{sec:abl_pipeline}

\begin{figure*}[tp]
    \centering
    \IfFileExists{figures/suppl/abl_pipeline.pdf}{%
        \includegraphics[width=0.88\linewidth]{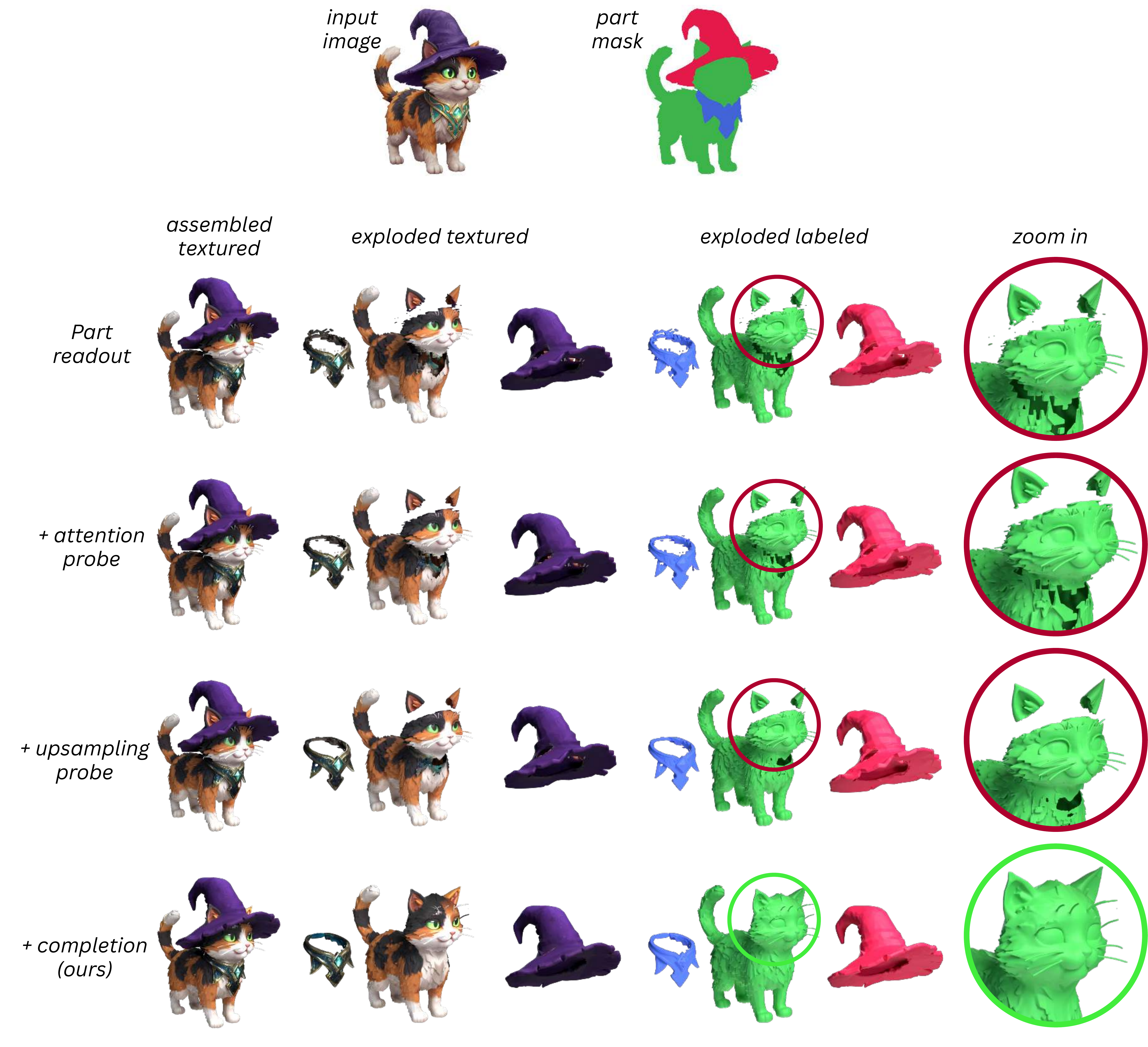}%
    }{%
        \fbox{\parbox[c][4.5cm][c]{0.95\linewidth}{\centering Placeholder: figures/suppl/abl\_pipeline.pdf}}%
    }
    \caption{\textbf{Visual pipeline ablation (companion to Main Paper Table~2).}
    Progression from \emph{Part readout} $\to$ \emph{+ attention probe} $\to$ \emph{+ upsampling probe} $\to$ \emph{+ completion}. Zoomed insets highlight boundary cleanup along the collar and hat rim, followed by in-place completion sealing the open cut on the cat's head beneath the hat.}
    \label{fig:abl_pipeline}
\end{figure*}

Complementing Main Paper Table~2, Figure~\ref{fig:abl_pipeline} illustrates the step-by-step effect of each module: the attention probe removes coarse misclassifications on the $64^3$ grid, the upsampling probe sharpens seam boundaries at $1024^3$ resolution, and in-place completion seals open internal cuts into solid parts.

\subsection{Attention Probe}
\label{sec:abl_probe}

\paragraph{Input cues.}
We ablate key input cues of the attention probe (Sec.~3.2) by retraining with one cue removed at a time.
Without multi-layer part attention, the probe keeps only shape layer 11 (the layer of the training-free readout); other cues are removed by zeroing their inputs.
All ablated variants are trained with the recipe of Sec.~\ref{sec:impl_details} on the same 757 procedural training views (a random quarter of the full set) with the same seed, alongside a second seed of the full probe to measure training variance.
We evaluate on 40 PartVerse-XL objects drawn at random from the 57 whose cells can be matched to the ground truth (Sec.~\ref{sec:attn_analysis}).
Each face of TRELLIS.2's mesh takes the probe's label of its $64^3$ cell without label clean-up or the upsampling probe, isolating the attention probe relative to the training-free readout.
We also report per-cell accuracy on visible and hidden cells as in Sec.~\ref{sec:attn_analysis}.

\begin{table}[t]
    \centering
    \footnotesize
    \setlength{\tabcolsep}{3pt}
    \caption{\textbf{Attention probe cues} on 40 PartVerse-XL objects (attention probe alone, without label clean-up or upsampling probe; CD $\times 1000$).
    Cells: share of $64^3$ cells within two cells of the ground-truth surface assigned to their ground-truth part.
    Middle rows are trained on 757 views; the last row is the released probe trained on all 3,000 views.}
    \label{tab:abl_probe_cues}
    \begin{tabular}{@{}lccccc@{}}
        \toprule
        & \multicolumn{2}{c}{Cells (\%)} & \multicolumn{3}{c}{Parts} \\
        \cmidrule(lr){2-3} \cmidrule(l){4-6}
        Variant & Visible & Hidden & CD$\downarrow$ & F@0.05$\uparrow$ & IoU$\uparrow$ \\
        \midrule
        Training-free readout & 93.6 & 73.7 & 60.1 & 0.852 & 0.548 \\
        \midrule
        All cues & 92.5 & 80.7 & 39.5 & 0.885 & 0.616 \\
        All cues, second seed & 92.2 & 80.8 & 40.9 & 0.879 & 0.612 \\
        w/o multi-layer attention & 92.6 & 80.1 & 42.7 & 0.880 & 0.606 \\
        w/o attention offset & 93.2 & 80.0 & 43.5 & 0.875 & 0.612 \\
        w/o look-alike contrast & 91.7 & 80.6 & 40.0 & 0.882 & 0.603 \\
        \midrule
        All cues, all views & \textbf{93.9} & \textbf{81.9} & \textbf{37.3} & \textbf{0.886} & \textbf{0.626} \\
        \bottomrule
    \end{tabular}
\end{table}

Table~\ref{tab:abl_probe_cues} shows where the attention probe improves over the training-free readout: hidden-cell accuracy rises from 73.7\% to 80.7\% (81.9\% on all views) and part CD drops from 60.1 to 39.5 (37.3 on all views), while visible-cell accuracy remains near 93--94\%.
Removing multi-layer attention or attention offset degrades part geometry most, increasing part CD by 2.5 and 3.3 over the mean of the two full runs (exceeding the 1.4 seed-to-seed variance).
Removing look-alike contrast primarily lowers surface IoU ($-0.011$) and visible-cell accuracy ($-0.7$ points), consistent with its role in disambiguating repeated or symmetric parts (Sec.~\ref{sec:supp_failures}).
Scaling from 757 to all 3,000 procedural views further improves every metric, lowering part CD to 37.3 and raising surface IoU to 0.626.

\paragraph{Size correction and sampling step.}
The exponent of the size correction in Eq.~(1) and readout accuracy across sampling steps are analysed in Sec.~\ref{sec:attn_analysis} (Figs.~\ref{fig:supp_size} and~\ref{fig:supp_timesteps}).
Overall accuracy is flat up to $e = 0.5$ and drops beyond it, with $e = 0.5$ giving the strongest gains on small hidden parts.
The shape stage is most part-selective at $t = 1$, where all inputs of the attention probe are read.

\subsection{In-Place Part Completion}
\label{sec:abl_completion}

\begin{figure*}[tp]
    \centering
    \IfFileExists{figures/suppl/abl_completion.pdf}{%
        \includegraphics[width=0.88\linewidth]{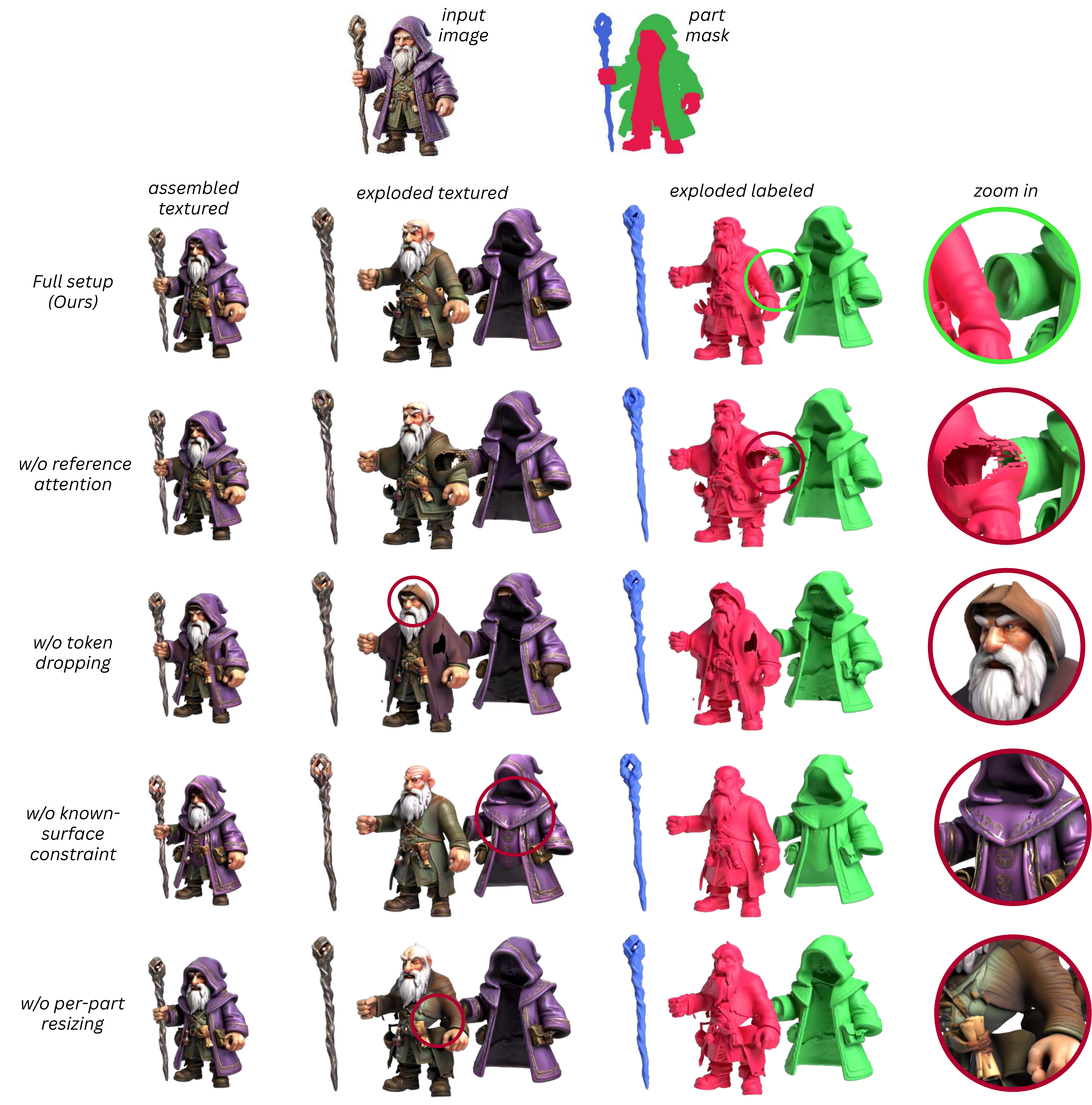}%
    }{%
        \fbox{\parbox[c][5cm][c]{0.95\linewidth}{\centering Placeholder: figures/suppl/abl\_completion.pdf}}%
    }
    \caption{\textbf{Visual ablation of in-place part completion.}
    Effect of removing context-aware reference self-attention (\emph{w/o reference attention}, Eq.~4), DINOv3 occluder token dropping (\emph{w/o token dropping}), surface-band anchors and hard latent resets (\emph{w/o known-surface constraint}), and normalized bounding-box scaling (\emph{w/o per-part resizing}), shown on both isolated parts and the reassembled object.}
    \label{fig:abl_completion}
\end{figure*}

Because many plausible interior caps and joints can match the same visible surface, Figure~\ref{fig:abl_completion} qualitatively ablates four design choices in our training-free in-place completion (Main Paper, Sec.~3.3):
\begin{itemize}
    \item \textbf{w/o reference attention:} Completing parts independently without context-aware reference self-attention (Eq.~4) causes interior geometry, appearance, and global alignment drift.
    \item \textbf{w/o token dropping:} Retaining DINOv3 image tokens from occluding neighboring parts causes surrounding geometry and textures (e.g., the wizard's hood) to bleed onto the completed part.
    \item \textbf{w/o known-surface constraint:} Removing surface-band anchors and hard latent resets allows visible exteriors to drift from the original object, altering appearance and part fit.
    \item \textbf{w/o per-part resizing:} Completing parts at the global object scale rather than in each part's normalized bounding box allocates fewer voxels to individual components, degrading local geometric and texture detail.
\end{itemize}

\section{Backbone Generalization}
\label{sec:other_slat}

\begin{figure*}[tp]
    \centering
    \IfFileExists{figures/emergent_slat.pdf}{%
        \includegraphics[width=\linewidth]{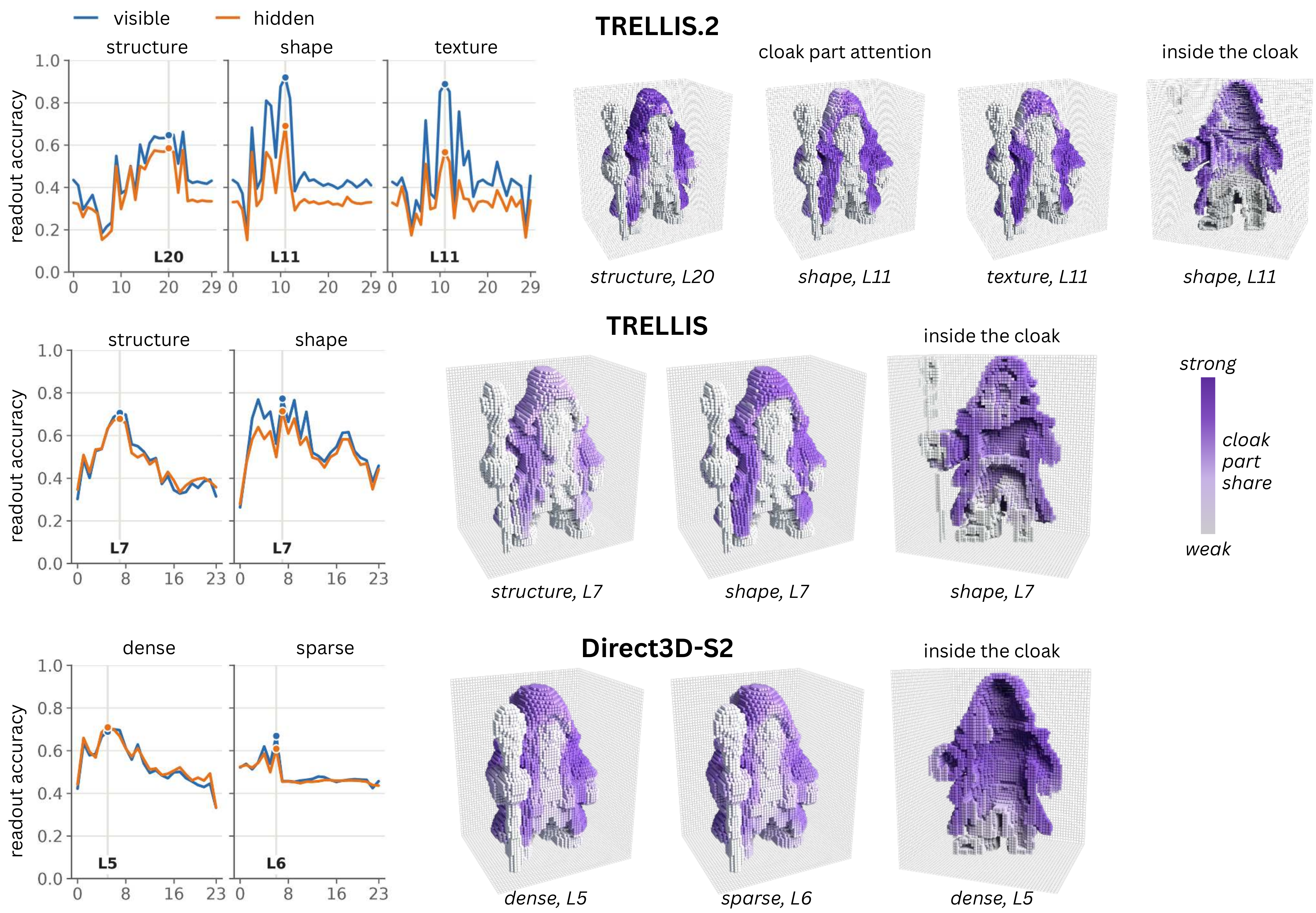}%
    }{%
        \fbox{\parbox[c][4cm][c]{0.95\linewidth}{\centering Placeholder: figures/emergent\_slat.pdf}}%
    }
    \caption{\textbf{Emergent part structure across structured-latent generators.} Qualitative and per-layer training-free readout results on TRELLIS~\cite{trellis} and Direct3D-S2~\cite{direct3ds2}, confirming that cross-attention naturally groups 3D cells by part across different frozen backbones.}
    \label{fig:emergent_slat}
\end{figure*}

To verify that emergent part structure is not specific to TRELLIS.2, we apply our training-free cross-attention readout (Sec.~3.1) to two additional frozen structured-latent image-to-3D generators: TRELLIS~\cite{trellis} and Direct3D-S2~\cite{direct3ds2}. As shown in Fig.~\ref{fig:emergent_slat}, both backbones exhibit the same emergent behavior---routing 3D cells to their corresponding 2D part masks without any 3D part supervision---confirming that our findings transfer across structured-latent architectures.

We further train our lightweight part probes (using the same procedural primitive dataset, with zero real 3D part annotations) on top of both frozen backbones. Table~\ref{tab:backbone_gen} reports the resulting part-level geometric metrics on PartVerse-XL, demonstrating consistent gains over the training-free readout across all three backbones.

\begin{table}[t]
    \centering
    \small
    \setlength{\tabcolsep}{4pt}
    \caption{\textbf{Backbone generalization on PartVerse-XL (100 objects).} Part-level geometry for our training-free readout and full pipeline (part probes + in-place completion) trained solely on procedural primitives across three frozen structured-latent generators.}
    \label{tab:backbone_gen}
    \begin{tabular}{@{}llccc@{}}
        \toprule
        Backbone & Variant & CD$\downarrow$ & F@0.05$\uparrow$ & Surf.\,IoU$\uparrow$ \\
        \midrule
        \multirow{3}{*}{TRELLIS~\cite{trellis}} & Readout & 74.9 & 0.748 & 0.491 \\
        & + Probes & \multirow{2}{*}{\textbf{61.6}} & \multirow{2}{*}{\textbf{0.759}} & \multirow{2}{*}{\textbf{0.535}} \\[-2pt]
        & \& completion & & & \\
        \addlinespace[3pt]
        \multirow{3}{*}{Direct3D-S2~\cite{direct3ds2}} & Readout & 74.6 & 0.702 & 0.467 \\
        & + Probes & \multirow{2}{*}{\textbf{70.0}} & \multirow{2}{*}{\textbf{0.717}} & \multirow{2}{*}{\textbf{0.506}} \\[-2pt]
        & \& completion & & & \\
        \midrule
        \multirow{3}{*}{\begin{tabular}{@{}l@{}}TRELLIS.2~\cite{trellis2}\\[-2pt](ours)\end{tabular}} & Readout & 60.4 & 0.794 & 0.550 \\
        & + Probes & \multirow{2}{*}{\textbf{56.0}} & \multirow{2}{*}{\textbf{0.800}} & \multirow{2}{*}{\textbf{0.556}} \\[-2pt]
        & \& completion & & & \\
        \bottomrule
    \end{tabular}
\end{table}

\section{Synthetic Data Rationale}
\label{sec:synth_data_rat}

Because the frozen 3D generator already provides global part grouping, our part probes do not need to learn semantic part definitions from scratch; instead, they learn a local, category-agnostic mapping from internal attention and decoder cues to crisp 3D boundaries. Consequently, a small set of procedurally generated primitive assemblies suffices for training.

To validate this claim, we evaluate our probes on the PartVerse-XL test set under two controlled settings (Table~\ref{tab:synth_vs_real}):
\begin{enumerate}
    \item \textbf{Synthetic vs.\ real training data:} At a matched budget of 3,000 training objects, training the probes on real 3D part annotations from PartVerse-XL~\cite{fullpart} yields no significant improvement over our procedural primitive dataset.
    \item \textbf{Data scaling:} Increasing the real PartVerse-XL training split from 1.5K to 3K and 6K objects produces negligible gains across all geometric metrics, confirming that probe performance saturates rapidly and does not benefit from larger annotated datasets.
\end{enumerate}

\begin{figure*}[tp]
    \centering
    \IfFileExists{figures/suppl/showcase_grid.pdf}{%
        \includegraphics[width=0.88\linewidth]{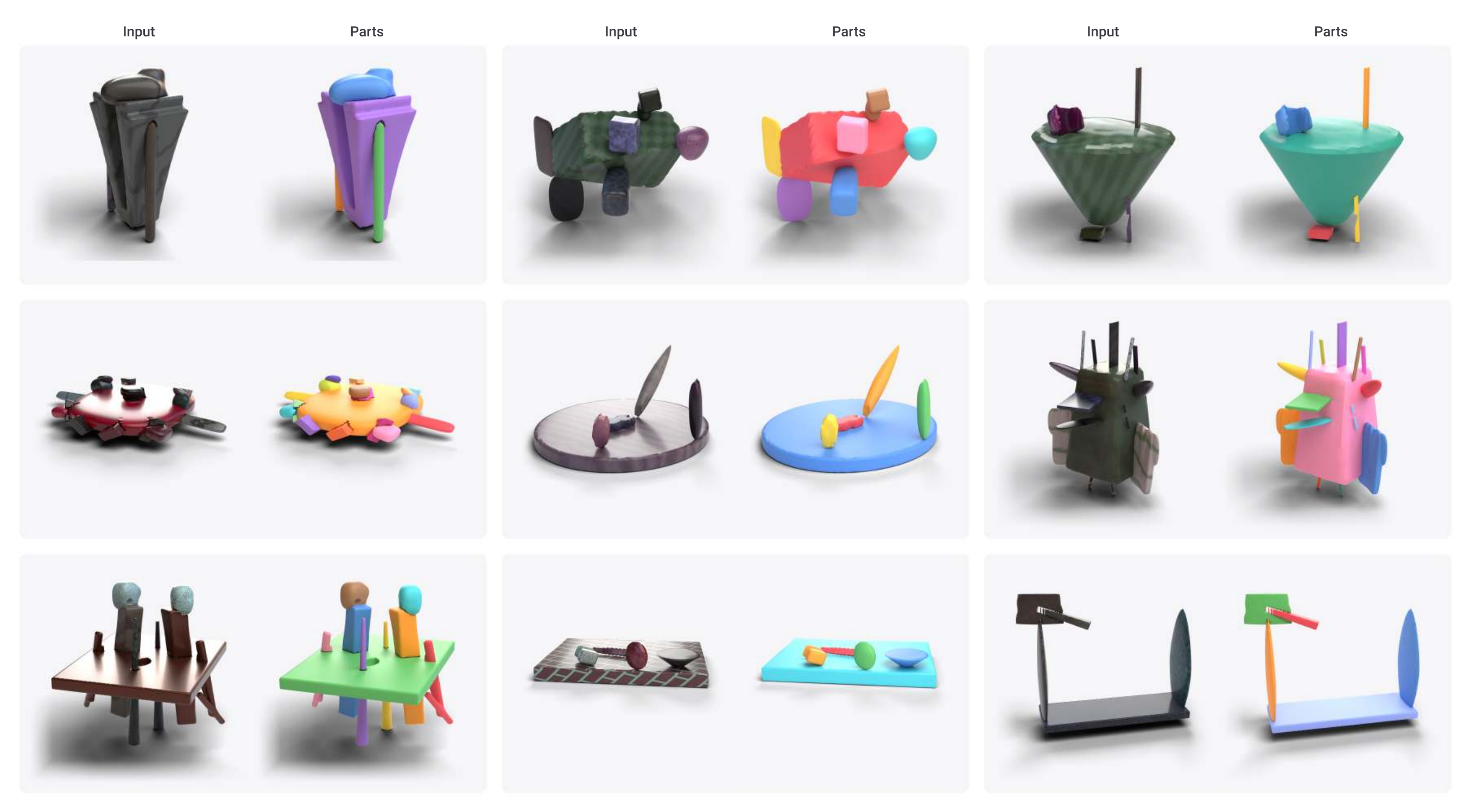}%
    }{%
        \fbox{\parbox[c][4cm][c]{0.95\linewidth}{\centering Placeholder: figures/suppl/showcase\_grid.pdf}}%
    }
    \caption{\textbf{Synthetic dataset samples.} Examples of procedurally generated primitive assemblies and their ground-truth part decompositions.}
    \label{fig:showcase_grid}
\end{figure*}

We train only on procedurally generated objects built from random primitives, with no object categories (Fig.~\ref{fig:showcase_grid}). Each object starts from one piece and grows by random attachment patterns, with every part a random primitive of random size, proportions and deformation. Parts touch, overlap or float, and get random PBR materials, sometimes shared between touching parts. We render each object like the benchmark inputs and let TRELLIS.2 rebuild it. Where the rebuild aligns well with the ground truth, we transfer the exact part labels onto TRELLIS.2's own voxels.

\begin{table}[t]
    \centering
    \small
    \setlength{\tabcolsep}{4.5pt}
    \caption{\textbf{Probe training data ablation on PartVerse-XL.} Training our lightweight part probes on real 3D part annotations (PartVerse-XL) offers no meaningful advantage over our 3K procedural primitive dataset, and scaling real training data from 1.5K to 6K samples does not improve results.}
    \label{tab:synth_vs_real}
    \begin{tabular}{lcccc}
        \toprule
        Training Data & Samples & CD$\downarrow$ & F@0.05$\uparrow$ & Surf.\,IoU$\uparrow$ \\
        \midrule
        \begin{tabular}{@{}l@{}}Procedural\\[-2pt]Primitives (Ours)\end{tabular} & 3.0K & \textbf{56.0} & \textbf{0.800} & 0.556 \\
        \midrule
        PartVerse-XL & 1.5K & 59.5 & 0.790 & 0.553 \\
        PartVerse-XL & 3.0K & 59.2 & 0.790 & \textbf{0.560} \\
        PartVerse-XL & 6.0K & 60.1 & 0.786 & 0.548 \\
        \bottomrule
    \end{tabular}
\end{table}

\section{Attention Analysis}
\label{sec:attn_analysis}

This section extends Sec.~3.1 of the main paper.
We follow the training-free readout of Eq.~(1) through the layers and steps of all three stages, look at what single 3D cells read in the image, study how cells hidden from the camera are labelled, and show where the readout succeeds and fails on real objects.

\paragraph{Setup.}
We use two sets of objects.
On the procedural primitives (Sec.~\ref{sec:synth_data_rat}), TRELLIS.2 generates its own object from each scene's image (seed 42).
The ground-truth parts are moved onto the generated $64^3$ cells, and a cell counts as visible when the input camera sees it.
Visibility depends on fitting the ground truth to the generated object, so we keep the 80 of 139 scenes where two independent fits agree on at least 85\% of the cells.
This gives 121k visible and 508k hidden cells.
We record attention at every cross-attention layer of the three stages at $t = 1$ and $t = 0.5$ (and, for Fig.~\ref{fig:supp_timesteps}, at five steps, with new noise on the same cells, and without the 3D position encoding), and score the cells whose ground-truth part has a mask; cells of parts without a mask are 0.4\% of all cells.
On PartVerse-XL we use the 100 benchmark objects with the input view, seed and protocol of Sec.~4 of the main paper.
To score single cells there, we take each cell into the ground-truth frame with the protocol's alignment of the readout's mesh and give it the part of the nearest ground-truth surface point, and we fit the input camera to the cells (silhouette and attention).
We score cells within two cells of the ground-truth surface, on the 57 objects where at least 85\% of the cells are.

\subsection{Across layers and steps}
\label{sec:supp_layers}

\begin{figure*}[t]
    \centering
    \includegraphics[width=\linewidth]{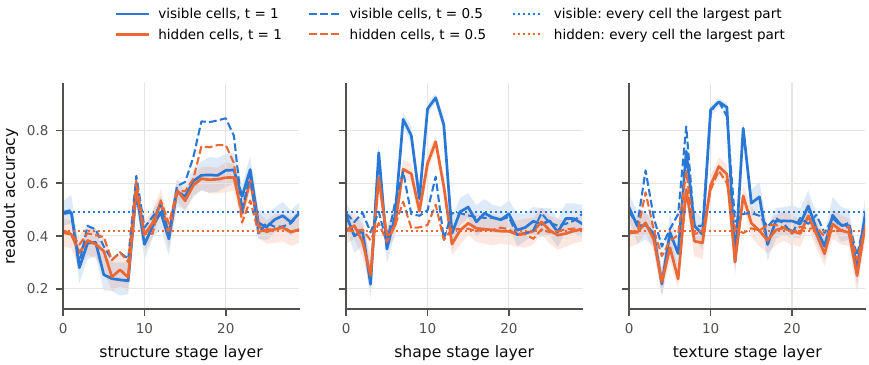}
    \caption{\textbf{Readout accuracy in every cross-attention layer.}
    Cells of TRELLIS.2's own object for 80 primitive scenes, visible and hidden from the camera, at the first sampling step ($t = 1$, solid, with 95\% intervals over scenes) and halfway ($t = 0.5$, dashed).
    Dotted: every cell labelled with the part that has the largest mask.
    The shape and texture stages peak at layer 11 at $t = 1$; the structure stage only becomes part-selective once its occupancy forms.}
    \label{fig:supp_layers}
\end{figure*}

Fig.~\ref{fig:supp_layers} extends Fig.~3e to both steps and all three stages.
As a floor, labelling every cell with the part that has the largest mask is right for 49.0\% of visible and 41.9\% of hidden cells.
The shape stage peaks sharply at layer 11 at $t = 1$, with 92.4\% of visible and 75.7\% of hidden cells correct (higher on hidden cells than the 69.1\% over all 3,000 scenes in Sec.~3.1, since filtering to $\ge 85\%$ fit agreement removes misaligned scenes).
The texture stage peaks at the same layer (90.8\% and 66.3\%).
In the last five layers of both stages the readout falls to the floor (45.0\% and 41.5\% in the shape stage): these layers no longer separate parts.

\begin{figure*}[t]
    \centering
    \includegraphics[width=\linewidth]{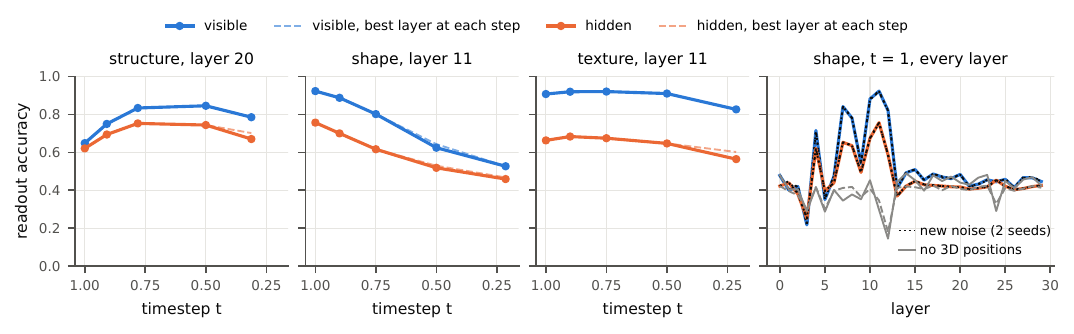}
    \caption{\textbf{Readout across sampling steps and noise}, the same 80 primitive scenes and cells as Fig.~\ref{fig:supp_layers}.
    Left three: accuracy against the sampling step at the layer we show for each stage (solid) and at the best layer of each step (dashed); the shape and texture samplers stop near $t = 0.21$, the structure sampler near $t = 0.31$.
    Right: the shape stage at $t = 1$ in every layer, with the original noise (solid), with new noise for the same cells (dotted, two seeds), and with the 3D position encoding switched off (grey; solid visible, dashed hidden).}
    \label{fig:supp_timesteps}
\end{figure*}

The step matters differently per stage (Fig.~\ref{fig:supp_timesteps}).
In the shape stage, accuracy is highest at the first step and falls as sampling proceeds, both at layer 11 and at the best layer of each step: from 92.4\% and 75.7\% at $t = 1$ to 80.2\% and 61.6\% at $t = 0.75$ and 62.4\% and 51.8\% at $t = 0.5$ (layer 11).
In the texture stage, accuracy barely changes until $t = 0.5$ (90.8--92.1\% and 64.7--68.3\%).
The structure stage behaves the other way: at $t = 1$ it stays coarse (64.8\% and 62.1\% at layer 20), and it reaches 83.4--84.6\% and 74.4--75.3\% between $t = 0.78$ and $t = 0.5$.
Its $16^3$ tokens tile the whole grid, and at $t = 1$ the object's occupancy is not decided yet.
The shape stage, by contrast, starts from the finished occupancy: at $t = 1$ its tokens hold only noise and the positions of the object's cells, and this is where the grouping is cleanest.
In practice, when the attention probe aggregates features across all three stages, we observed no measurable difference between extracting structure-stage attention at $t = 0.5$ versus $t = 1$; for simplicity, we therefore extract cross-attention at $t = 1$ across all stages.

The noise these tokens hold plays no part in the grouping.
We run the shape stage again on the same cells from two other noise samples (Fig.~\ref{fig:supp_timesteps}, right).
At layer 11, the readout gives the same part to 98.5\% of visible and 94.6\% of hidden cells as with the original noise, and its accuracy changes by at most 0.3 points; over all 30 layers it changes by at most 0.9 points.
At $t = 1$ a cell's token differs from the others only in its noise and its position.
The shape stage sees positions only through the rotary position embedding of its self-attention.
When we switch that embedding off, the grouping disappears: at layer 11 the readout falls to 29.7\% of visible and 34.6\% of hidden cells, below labelling every cell with the largest part (49.0\% and 41.9\%), because 85\% of each object's cells take the same part.
No layer does better than that floor (at most 48.9\% and 42.5\%).
So the grouping comes from the positions of the cells, read against the image, and not from the noise they hold.

\subsection{What a single cell reads}
\label{sec:supp_cells}

\begin{figure*}[t]
    \centering
    \includegraphics[width=\linewidth]{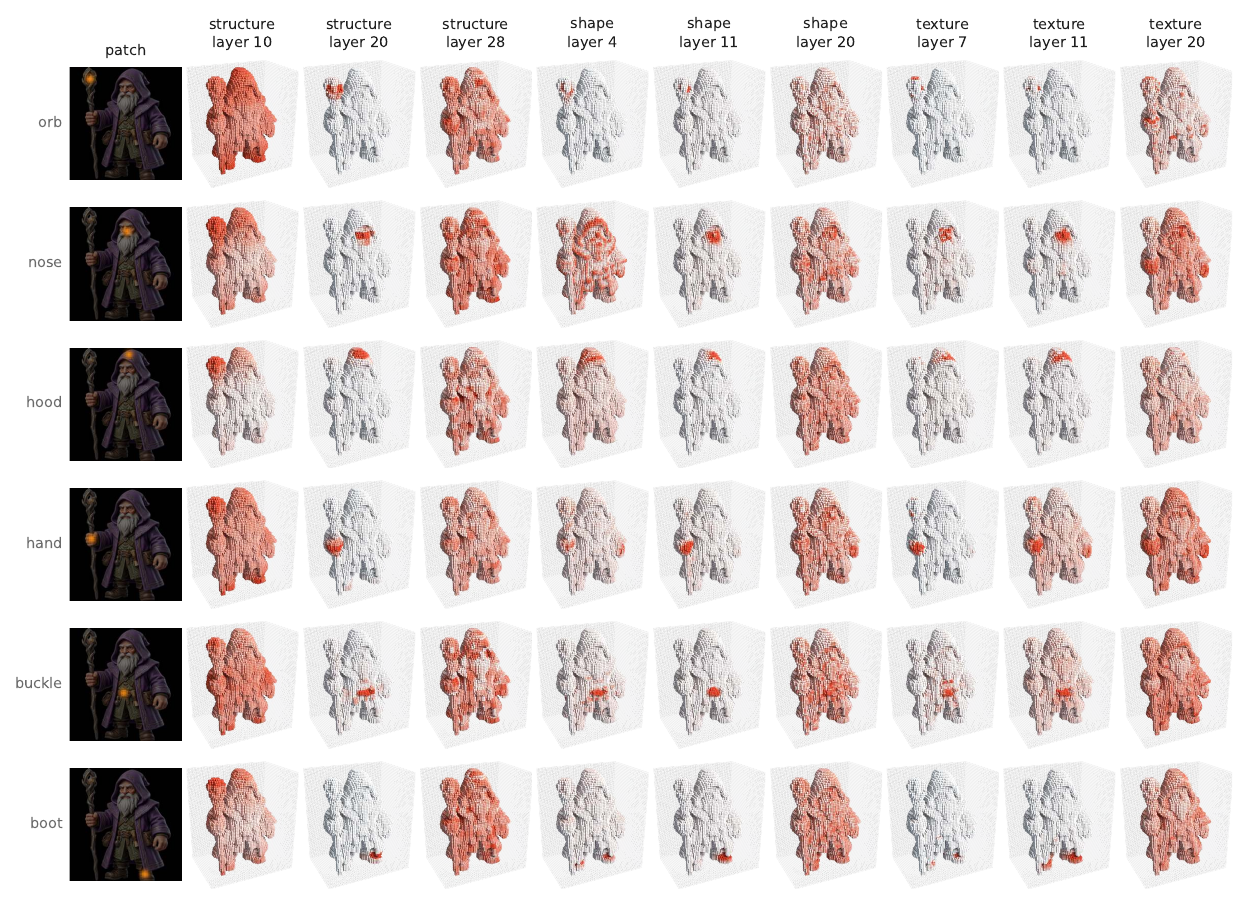}
    \caption{\textbf{Where one image patch lands in 3D.}
    For each marked patch (left), every $64^3$ cell of the wizard is coloured by the attention it gives that patch (head mean, $t = 1$).
    In the middle layers of each stage the patch lights up a compact region on the part under it, like a camera ray.
    Early and late layers spread it over the object.}
    \label{fig:supp_patch_to_3d}
\end{figure*}

\begin{figure*}[t]
    \centering
    \includegraphics[width=\linewidth]{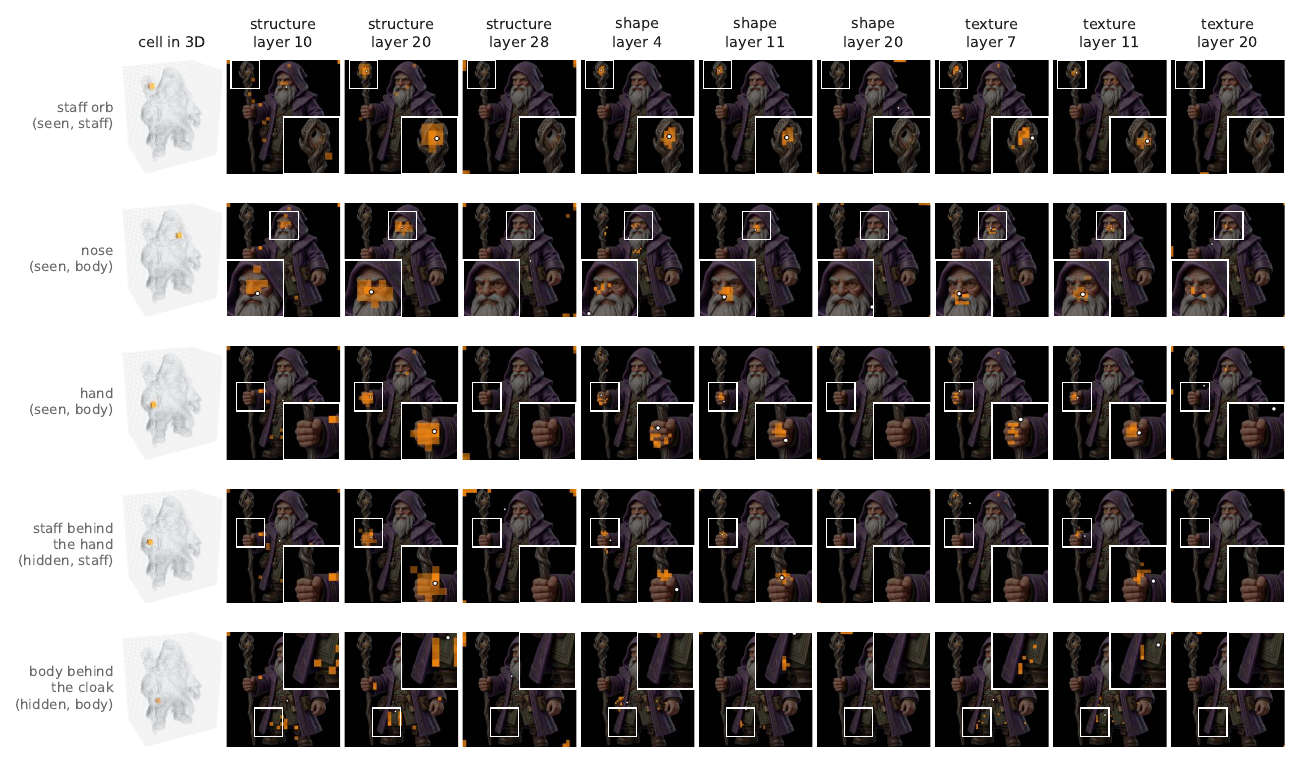}
    \caption{\textbf{Where one 3D cell looks in the image.}
    Left: the cell (orange) among the wizard's $64^3$ cells, with whether the camera sees it and its part.
    Right: the 16 image patches it attends to most (orange; stronger is more attention; head mean, $t = 1$).
    White dot: their attention-weighted centre.
    Inset: the framed window, enlarged; the window is the same in every column.
    Seen cells look at the patch they project to.
    Hidden cells look at visible pixels of their own part near the occluder, such as the staff around the fist.}
    \label{fig:supp_cell_looks}
\end{figure*}

Figs.~\ref{fig:supp_patch_to_3d} and~\ref{fig:supp_cell_looks} show the same attention from both sides on the wizard.
From the image side, a patch selects a compact set of cells on the part it shows.
From the 3D side, a seen cell (the staff's orb, the nose, the hand) attends to the patches it projects to.
A hidden cell attends to visible pixels of its own part near the occluder: the staff hidden inside the fist reads mostly the visible staff around the fist.
The body behind the cloak reads few, scattered patches, which is where the readout is least certain.

On the primitives, the counts agree.
At shape layer 11, most of a cell's top-16 attention goes to the five special tokens of the image encoder (79\% for visible and 81\% for hidden cells), which belong to no image position.
Of the attention on image patches, 89\% falls on the cell's own part for visible cells and 73\% for hidden cells; the background gets 1\% or less.

\subsection{Hidden cells}
\label{sec:supp_hidden}

\begin{figure*}[t]
    \centering
    \includegraphics[width=\linewidth]{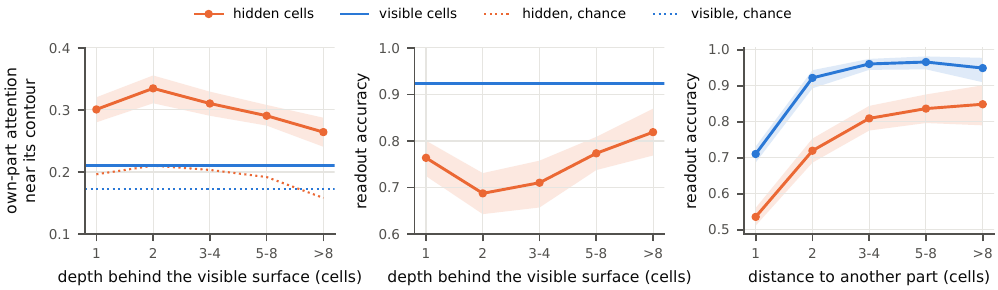}
    \caption{\textbf{Hidden cells}, shape stage layer 11, $t = 1$, 80 primitive scenes, 95\% intervals over scenes.
    Left: the share of a cell's attention on its own part that falls within 8 pixels of that part's contour (at $1024^2$), against the contour's share of the mask area (chance).
    Middle: readout accuracy against the cell's distance to the nearest visible cell.
    Right: readout accuracy against the cell's distance to the nearest cell of another part.}
    \label{fig:supp_hidden}
\end{figure*}

Fig.~\ref{fig:supp_hidden} (left) measures the contour effect of Fig.~3d using total own-part attention against an explicit chance level (complementing the top-attended-patch statistic in Sec.~3.1).
Of the attention a hidden cell gives its own part, 29.7\% falls within 8 pixels of the part's contour, against 19.0\% if it were spread evenly over the mask.
Visible cells show a smaller excess (21.1\% against 17.2\%).
The excess holds at every depth behind the visible surface.
Counted over whole patches, 69\% of a hidden cell's patch attention lands on patches that touch a part contour, against 52\% for visible cells, while such patches are 43\% of the object's patches.

Hidden cells are not labelled worse the deeper they lie (Fig.~\ref{fig:supp_hidden}, middle).
Accuracy is 76.4\% one cell behind the visible surface, 68.8\% two cells behind and 81.9\% beyond eight cells, where cells mostly sit inside large parts.
Nor are hidden cells copies of the surface in front of them: giving each hidden cell the readout label of its nearest visible cell is right for 65.2\% of hidden cells, 10.5 points below the readout.
On PartVerse-XL objects the readout labels 94.0\% of visible and 75.5\% of hidden cells correctly; there the nearest visible cell's label reaches 72.6\%, 2.9 points below the readout.
The gap is smaller than on the primitives because real objects are mostly shells, where a hidden cell usually lies on the same part as the visible surface next to it.

Errors gather at seams (Fig.~\ref{fig:supp_hidden}, right).
Within one cell of another part, the readout labels 71.1\% of visible and 53.6\% of hidden cells correctly; three or more cells away, 96--97\% and 81--85\%.
This is the error the upsampling probe targets (Sec.~3.2).

\subsection{More objects}
\label{sec:supp_gallery}

\begin{figure*}[t]
    \centering
    \includegraphics[width=\linewidth]{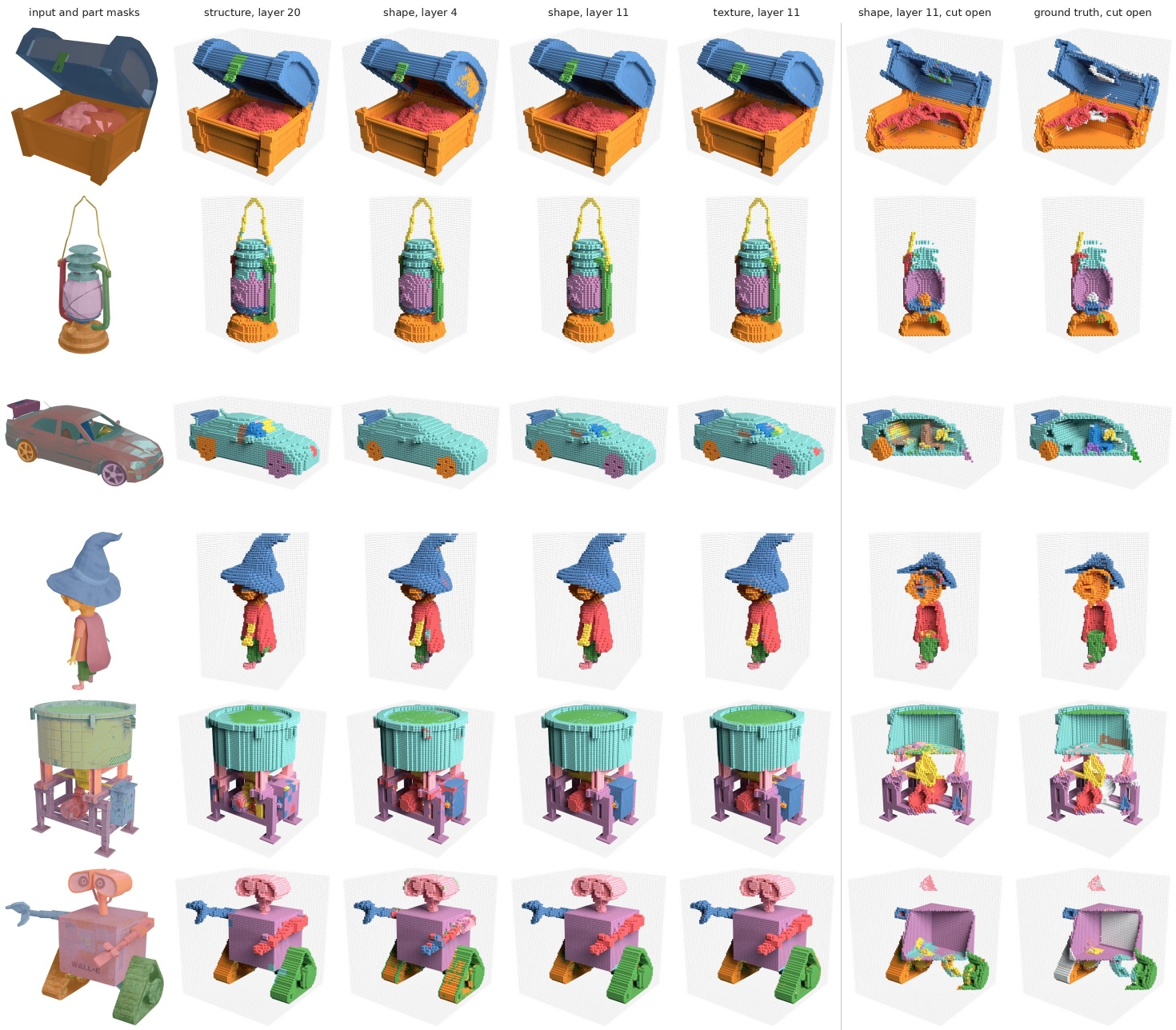}
    \caption{\textbf{The training-free readout across stages on PartVerse-XL objects} (TRELLIS.2, seed 42, benchmark input view, $t = 1$), seen from the input camera.
    Each $64^3$ cell takes the colour of the part with the largest size-corrected attention of Eq.~(1); mask colours match the cell colours.
    Last two columns: the front half of the cells removed (a plane through the middle, facing the camera), showing cells the camera cannot see.
    Ground truth: each cell takes the part of the nearest ground-truth surface; white cells have no ground-truth surface within two cells, and parts without a mask take colours after the last mask's.}
    \label{fig:supp_gallery}
\end{figure*}

Fig.~\ref{fig:supp_gallery} repeats the readout on six PartVerse-XL objects.
The structure stage already places the parts, shape layer 4 is noisy at part borders, and shape and texture layer 11 are the cleanest, as on the primitives.
Cut open, the cells behind the visible surface keep the parts of the image: the treasure inside the chest, the burner inside the lamp's glass, the seats and dashboard inside the car, and the body and legs under the small wizard's cloak and hat.
The readout also labels interior cells that have no ground-truth surface, such as the inside of WALL-E's body, with the part around them.
Where it errs inside, it confuses neighbouring parts of similar look, such as the car's seats and the mixer's gears.

\subsection{Why the readout beats part generators}
\label{sec:supp_why}

\begin{table}[t]
    \centering
    \footnotesize
    \setlength{\tabcolsep}{3pt}
    \caption{\textbf{Geometry against labels} on PartVerse-XL (100 objects, main protocol; CD $\times 1000$).
    Baseline rows are repeated from Main Paper Table~1.
    To compare directly against same-mesh ground-truth label oracles, all diagnostic rows here evaluate a fixed single-seed (seed~42) TRELLIS.2 mesh without completion (causing slight numerical differences from the full pipeline ablation in Main Paper Table~2): \emph{Readout, per cell} assigns each face the readout label of its $64^3$ cell; \emph{Cleaned up} applies our label clean-up and upsampling; \emph{Oracles} label each face with the nearest ground-truth part, among masked parts or among all parts.}
    \label{tab:supp_why}
    \begin{tabular}{@{}lccccc@{}}
        \toprule
        & \multicolumn{3}{c}{Parts} & \multicolumn{2}{c}{Object} \\
        \cmidrule(lr){2-4} \cmidrule(l){5-6}
        Method & CD$\downarrow$ & F@0.05$\uparrow$ & IoU$\uparrow$ & CD$\downarrow$ & F@0.05$\uparrow$ \\
        \midrule
        OmniPart & 77.0 & 0.710 & 0.467 & 35.3 & 0.917 \\
        SegviGen & 87.7 & 0.709 & 0.479 & 31.2 & 0.942 \\
        X-Part & 84.0 & 0.701 & 0.392 & 31.3 & 0.941 \\
        HoloPart & 91.3 & 0.676 & 0.400 & 36.6 & 0.920 \\
        FullPart & 87.2 & 0.666 & 0.408 & 46.0 & 0.875 \\
        \midrule
        Readout, per cell & 83.5 & 0.739 & 0.478 & 32.6 & 0.931 \\
        Readout, cleaned up & 63.3 & 0.786 & 0.547 & 32.6 & 0.931 \\
        Part probes & 54.0 & 0.794 & 0.583 & 32.3 & 0.922 \\
        \midrule
        Oracle, visible parts & 33.4 & 0.852 & 0.745 & 32.6 & 0.931 \\
        Oracle, all parts & 33.2 & 0.909 & 0.785 & 32.6 & 0.931 \\
        \bottomrule
    \end{tabular}
\end{table}

\begin{figure}[t]
    \centering
    \includegraphics[width=0.62\linewidth]{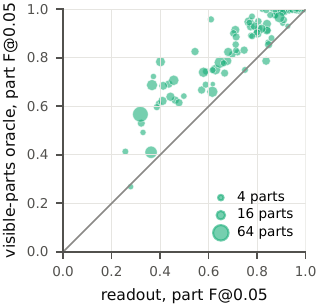}
    \caption{\textbf{Per-object part F@0.05} of the per-cell readout against the visible-parts oracle on the same mesh (PartVerse-XL, 100 objects; marker size: number of ground-truth parts).
    The gap is the cost of the readout's labels alone.}
    \label{fig:supp_scatter}
\end{figure}

Table~\ref{tab:supp_why} separates the object's geometry from its part labels.
The geometry is not where the readout gains: TRELLIS.2's object (object F@0.05 0.931) is on par with those of SegviGen (0.942), X-Part (0.941) and OmniPart (0.917).
Yet even the per-cell readout, with no clean-up, has a higher part F@0.05 than every baseline (0.739 against at most 0.710) and matches the best part IoU (0.478 against 0.479).
SegviGen and X-Part start from geometry as good as ours and still reach only 0.709 and 0.701, so the difference lies in how the parts are found.
Its part CD is worse than OmniPart's (83.5 against 77.0): per-cell labels scatter small islands across the surface, which the clean-up removes (63.3; 60.4 in the full pipeline setup of Main Paper Table~2).

We see three reasons in the analysis above.
First, the labels come from the attention that builds the object, in the object's own frame, so no 2D segmentation has to be lifted or matched to a separately generated shape.
Second, every predicted part is one input mask, and every cell gets exactly one label, so the parts cover the object once, with no overlaps, no gaps, and a known correspondence to the image.
Third, hidden cells are labeled from the image as well (Sec.~\ref{sec:supp_hidden}), not only the visible surface.

The oracles bound what labels can add on this geometry.
With ground-truth labels among the parts that have a mask, part F@0.05 rises to 0.852; with all parts, to 0.909.
So, on the same mesh, the per-cell readout's labeling costs 0.113 and the missing hidden parts cost 0.057 (Fig.~\ref{fig:supp_scatter}: the oracle is above the readout on 95 of 100 objects).
The part probes recover about half of the labeling gap (0.794 on this fixed single-seed mesh; 0.800 in Main Paper Table~2).

\subsection{Where the readout fails}
\label{sec:supp_failures}

\begin{figure*}[tp]
    \centering
    \includegraphics[width=0.84\linewidth]{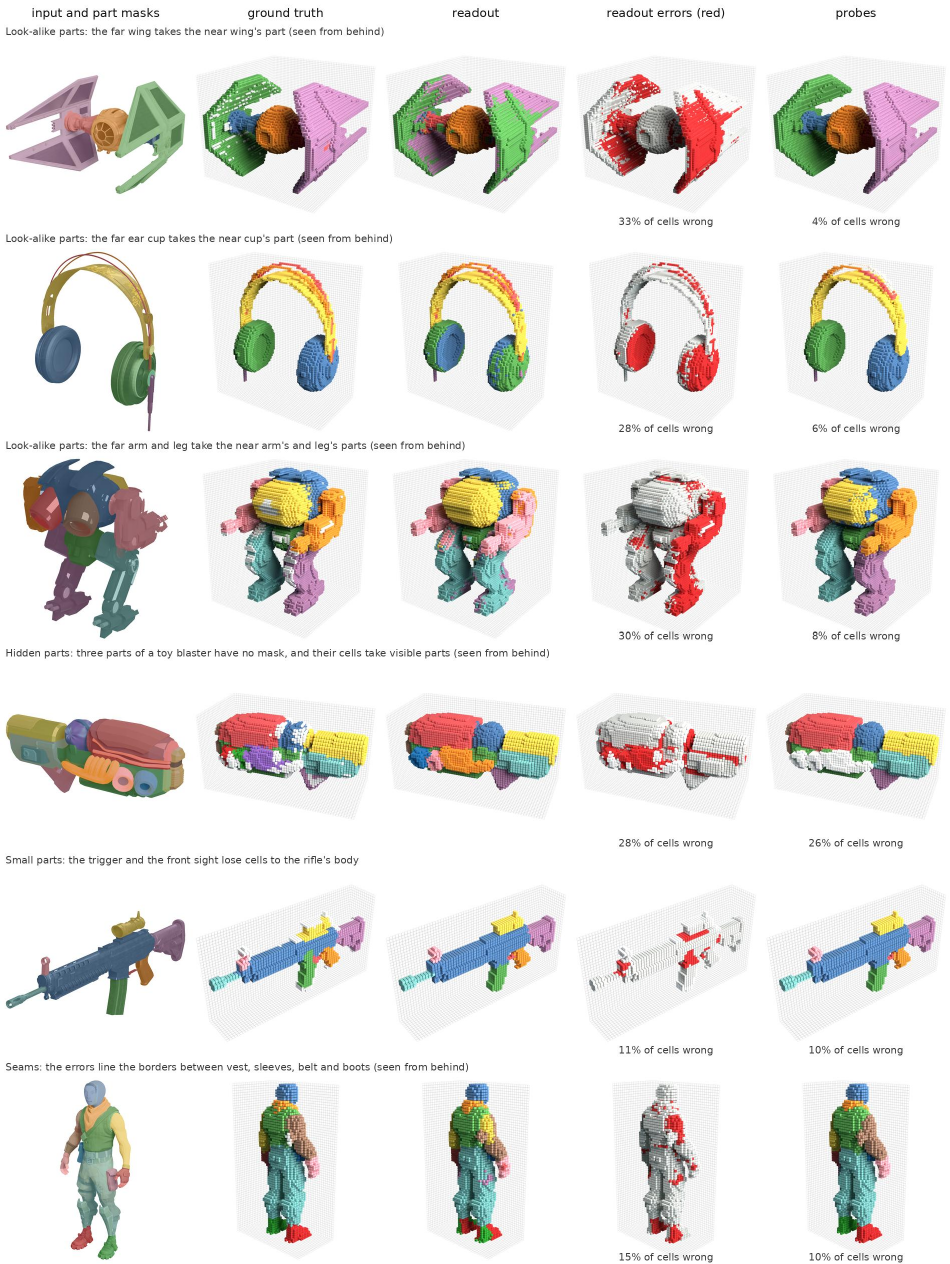}
    \caption{\textbf{Where the readout fails} (PartVerse-XL, TRELLIS.2, seed 42, $64^3$ cells), each object from the side where the readout errs most.
    \emph{Ground truth}: each cell takes the part of the nearest ground-truth surface (white: no ground-truth surface within two cells due to shape mismatch between the generated object and ground truth; unmasked ground-truth parts take colours after the last mask's).
    \emph{Readout}: shape layer 11, $t = 1$.
    \emph{Readout errors}: red where a scored cell's predicted part differs from its ground-truth part.
    \emph{Probes}: the attention probe's labels on the same cells (light grey: its \emph{none} class for cells outside the input masks).
    Below: the share of scored cells that are wrong.}
    \label{fig:supp_failures}
\end{figure*}

\begin{figure*}[t]
    \centering
    \includegraphics[width=\linewidth]{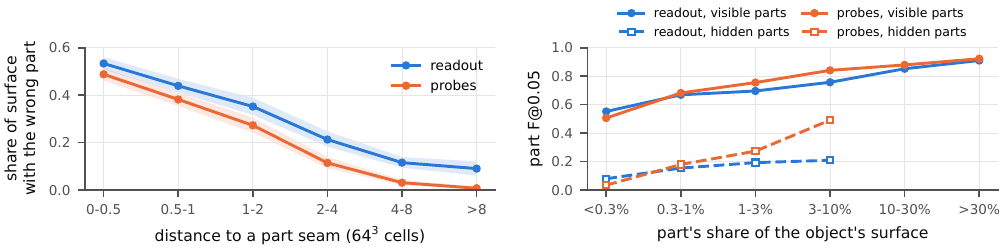}
    \caption{\textbf{Errors on PartVerse-XL} (100 objects, 95\% intervals).
    Left: share of the predicted surface whose part differs from the nearest ground-truth part, by the distance of that point to the nearest seam between ground-truth parts.
    Right: part F@0.05 of each ground-truth part by its share of the object's surface, for parts with and without a mask.}
    \label{fig:supp_pvx_fail}
\end{figure*}

Fig.~\ref{fig:supp_failures} shows one example of each failure on PartVerse-XL, and Fig.~\ref{fig:supp_pvx_fail} measures them over the benchmark.

\begin{figure*}[t]
    \centering
    \includegraphics[width=\linewidth]{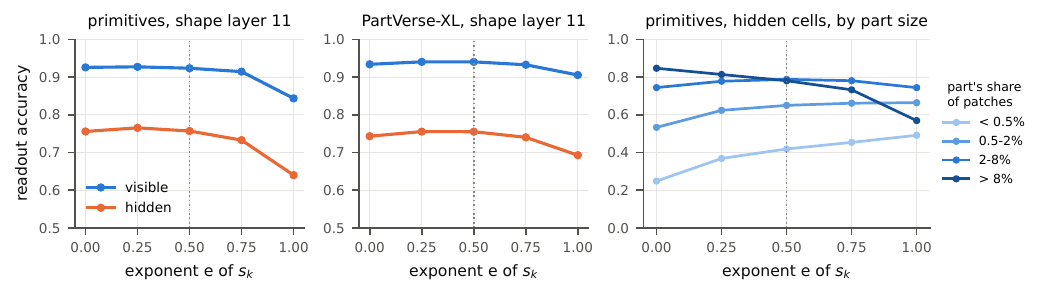}
    \caption{\textbf{Size correction.} Readout accuracy with $a_k / s_k^{e}$ in place of Eq.~(1) ($e = 0.5$, dotted line), shape layer 11, $t = 1$.
    Left: 80 primitive scenes. Middle: 57 PartVerse-XL objects. Right: hidden cells of the primitive scenes, by the part's share of the image patches.}
    \label{fig:supp_size}
\end{figure*}

\paragraph{Small parts.}
Without a correction, larger masks collect more attention by area alone, and small parts lose (Fig.~\ref{fig:supp_size}).
For parts under 0.5\% of the patches, the correction of Eq.~(1) raises accuracy from 57.3\% to 70.2\% on visible cells and from 24.9\% to 41.9\% on hidden cells.
A full correction helps small parts more but hurts large ones (82.5\% and 56.9\% for parts over 8\%, against 95.9\% and 78.1\% with ours).
Over all cells the square root matches no correction (92.4\% against 92.6\% visible, 75.7\% against 75.6\% hidden), while the full correction falls to 84.4\% and 64.0\%.
Over the exponents in between, overall accuracy is flat up to 0.5 and falls beyond it, on the primitives and on PartVerse-XL alike (Fig.~\ref{fig:supp_size}, left and middle); the best exponent, 0.25, is at most one point above 0.5.
Within that flat range, 0.5 gives small hidden parts the most (41.9\% against 36.9\% at 0.25 for parts under 0.5\% of the patches), so it is the largest exponent that costs nothing overall.
Parts under 0.5\% of the patches remain the hardest case.
On PartVerse-XL, visible parts under 1\% of the object's surface reach a part F@0.05 of 0.63, against 0.87 for parts over 10\% (Fig.~\ref{fig:supp_pvx_fail}, right); the probes do not change the smallest parts (0.62 and 0.89).
The rifle in Fig.~\ref{fig:supp_failures} (fifth row) shows the pattern: its trigger and front sight hold about 1\% of the cells each, the readout gets 28\% and 46\% of their cells right and gives the rest to the body, and the attention probe does not fix them (20\% and 38\%).

\paragraph{Look-alike parts.}
Parts that look the same in the image, such as a pair of wheels or two boots, attract each other's cells.
On the primitives, where the scene lists such twins, cells of a visible twin go to its twin 32.6\% of the time, against 6.0\% to an equal number of other parts.
A twin without a mask sends 74\% of its cells to a visible twin.
On PartVerse-XL this is the clearest failure (Fig.~\ref{fig:supp_failures}, first three rows).
Seen from behind, the far half of a symmetric object takes the near half's part: 37\% and 28\% of the cells of the two wings of a spacecraft go to the other wing, 41\% and 27\% of the two ear cups of a headset go to the other cup, and a mech's far arm and far leg give 75\% and 58\% of their cells to the near arm and leg.
The attention probe, which compares each cell with the look-alike part (Sec.~3.2), fixes most of these: both wings, both cups and the mech's far arm and leg become 98--100\% correct.
Over the benchmark, look-alike parts cause at least half of the readout's wrong cells on 15 of the 57 objects, and on those the attention probe fixes a median of 64\% of the wrong cells.
Over all 57 objects, 18.5\% of the readout's cells are wrong and 11.9\% of the attention probe's.

\paragraph{Hidden parts.}
A ground-truth part that no 2D mask covers has no mask attention to read, so the training-free readout cannot name it as a separate part.
In the PartVerse-XL benchmark, 134 of 1291 ground-truth parts (10.4\%) are hidden from the input view, in 45 of the 100 objects.
Their cells on the generated mesh carry a ground-truth part label whenever a ground-truth part lies within two cells (distinct from white cells, which lie $>2$ cells from any ground-truth surface due to shape differences).
Without a \emph{none} option, the readout assigns these unmasked cells to visible parts: three unmasked parts of the toy blaster have 10\% of the object's cells, and the readout sends all of them to visible parts (Fig.~\ref{fig:supp_failures}, fourth row).
The attention probe's \emph{none} class captures unmasked cells rather than forcing them into visible masks---assigning 55\% of the blaster's unmasked cells (34--65\% per part) and 87--88\% of the sedan's unmasked far-wheel cells to \emph{none}---which allows unmasked regions to be separated as their own candidate components, lifting larger hidden parts to 0.49 part F@0.05 between 3 and 10\% of the surface (vs.\ 0.21 for the readout).
Even so, hidden parts reach only 0.12 part F@0.05 under 1\% of the surface and cost 0.057 part F@0.05 across the benchmark with perfect visible labels (Table~\ref{tab:supp_why}), because specifying arbitrary completely occluded parts without 2D mask cues still requires multi-view inputs or interactive 2D image editing (Main Paper, Sec.~4.2).

\paragraph{Seams.}
On PartVerse-XL, 48\% of the readout's surface within one cell of a seam has the wrong part, against 10.5\% more than four cells away (Fig.~\ref{fig:supp_pvx_fail}, left).
The probes remove most of the errors away from seams (2.1\% beyond four cells) but fewer at the seam itself (43\%), so 77\% of their remaining errors lie within two cells of a seam.
Part of this is the measurement: within a cell of a seam, the nearest ground-truth part is itself uncertain.
The character in the last row of Fig.~\ref{fig:supp_failures} shows the typical pattern: its errors line the borders between vest, sleeves, belt and boots, and 64\% of its wrong cells touch a cell of another ground-truth part.

\section{Runtime and Memory Analysis}
\label{sec:efficiency}

Table~\ref{tab:efficiency} reports end-to-end inference time and peak GPU memory on a representative 10-object subset (5 PartVerse-XL, 5 PartObjaverse-Tiny; 3--31 parts, mean 13.8 vs.\ 11.4 across the full 300-object benchmarks), measured sequentially on a single NVIDIA RTX~6000~Ada (48~GB).

Among geometry-only part-completion baselines, our geometry-only mode (429~s, 25.3~GB) is faster and uses less memory than X-Part (532~s, 33.1~GB), and runs nearly $3\times$ faster than HoloPart (1236~s). In textured mode, we outperform FullPart (561~s vs.\ 682~s; 27.4~GB vs.\ 32.2~GB)---the only other baseline that generates each part at full 3D resolution, building on OmniPart's predicted bounding boxes. While OmniPart (285~s) and lighter geometry-only baselines (PartPacker, PartCrafter, SegviGen, AutoPartGen) run faster, they achieve substantially lower geometric fidelity and part accuracy (Main Paper, Table~1).

\begin{table}[t]
    \centering
    \footnotesize
    \setlength{\tabcolsep}{3.5pt}
    \caption{\textbf{End-to-end runtime and peak GPU memory.} Mean time per object and peak VRAM across the 10-object subset on an RTX~6000~Ada (48~GB), including all prerequisite stages. $^{*}$~Image-only input, without part masks.}
    \label{tab:efficiency}
    \begin{tabular}{@{}lcc@{}}
        \toprule
        Method & Time (s)$\downarrow$ & VRAM (GB)$\downarrow$ \\
        \midrule
        \multicolumn{3}{@{}l}{\textit{Geometry-only}} \\
        \midrule
        PartPacker$^{*}$~\cite{partpacker}                         & 30 & 8.8 \\
        PartCrafter$^{*}$~\cite{partcrafter}                       & 149 & 13.5 \\
        TRELLIS.2\,+\,SegviGen~\cite{segvigen}                     & 158 & 13.9 \\
        AutoPartGen~\cite{autopartgen}                             & 235 & 22.1 \\
        TRELLIS.2\,+\,P3-SAM\,+\,X-Part$^{*}$~\cite{xpart}         & 532 & 33.1 \\
        TRELLIS.2\,+\,P3-SAM\,+\,HoloPart$^{*}$~\cite{holopart}    & 1236 & 17.4 \\
        \textbf{Ours (geom.\ only)}                                & 429 & 25.3 \\
        \midrule
        \multicolumn{3}{@{}l}{\textit{Textured}} \\
        \midrule
        OmniPart~\cite{omnipart}                                   & 285 & 22.2 \\
        OmniPart\,+\,FullPart~\cite{fullpart}                      & 682 & 32.2 \\
        \textbf{Ours}                                              & 561 & 27.4 \\
        \bottomrule
    \end{tabular}
\end{table}

\section{Extended Metrics and Quantitative Setup}
\label{sec:extended_quantitative}

\paragraph{Evaluation Setup.}
For all mask-conditioned methods on the quantitative benchmarks (PartVerse-XL and PartObjaverse-Tiny), input 2D part masks are obtained by rendering the dataset's ground-truth 3D part labels from the input camera view. For in-the-wild images without ground-truth annotations, we obtain 2D part masks using SAM3~\cite{sam3}. Baselines that do not take 2D masks as input are evaluated without them (marked with~$^\ast$, consistent with Table~1 in the main paper).

\paragraph{Alignment and Normalization.}
Each ground-truth object is scaled once into the unit cube $[-0.5, 0.5]^3$ centered on its bounding box by its largest extent. We evaluate each prediction across 24 azimuth rotations about the vertical axis ($15^\circ$ increments); after each rotation, the prediction is normalized into its own unit cube (since non-$90^\circ$ rotations alter the axis-aligned bounding box), and the rotation minimizing symmetric Chamfer distance to the ground truth on a fixed 20,000-point subsample is selected. All predicted parts share this single global rotation, center, and scale---no ICP, scale fitting, or per-part alignment is applied.

\paragraph{Part-to-Ground-Truth Matching.}
In the aligned frame, we compute a single Hungarian assignment per object using symmetric Chamfer distance between parts (4,096 points per part), applied identically to all methods regardless of whether they take 2D masks as input. Part CD and part-level appearance metrics are averaged over matched pairs only. Part F-score and Surface IoU are averaged over all ground-truth parts (including hidden ones), with unmatched ground-truth parts scoring 0; surplus predicted parts remain unmatched without penalty.

\paragraph{Metrics and Rendering.}
Geometric metrics are computed on 100,000 area-weighted surface points per mesh with a fixed random seed. Chamfer Distance (CD) is the sum of the two directional mean nearest-neighbor $L_2$ distances (neither squared nor halved), reported $\times 10^3$. F-score measures the harmonic mean of precision and recall at distance threshold $\tau$ of the unit cube ($\tau = 0.05$ in Table~1; $\tau \in \{0.01, 0.02, 0.05, 0.1\}$ in Table~\ref{tab:ext_fscore}). For Surface IoU, each ground-truth surface point inherits the label of its nearest predicted point (mapped to the ground-truth part it is matched to); per-part IoU compares each part's ground-truth points against the points assigned its label, averaged over all ground-truth parts.

For visual appearance, we render 9 views per object---the input view plus 8 novel views ($45^\circ$ azimuth increments, $20^\circ$ elevation)---at $512 \times 512$ resolution on a white background under fixed studio lighting, framing the unit cube with a $5\%$ margin at the benchmark camera distance. Object-level appearance computes LPIPS (VGG), CLIP (ViT-L/14), and DINO (DINOv2) similarity against the textured ground truth averaged over all 9 views. Zoomed-part metrics render each isolated ground-truth part and its matched predicted part in their global object poses, cropping the same 9 views to a square window $1.25\times$ the ground-truth part's 2D projection.

\paragraph{Extended Geometry Metrics.}
Table~\ref{tab:ext_fscore} expands our geometric evaluation on PartVerse-XL and PartObjaverse-Tiny by reporting F-score across four thresholds ($\tau \in \{0.01, 0.02, 0.05, 0.1\}$). Across all thresholds, our method maintains a clear margin on part-level metrics while matching the top object-level accuracy.

\paragraph{Extended Appearance Metrics.}
Table~\ref{tab:ext_appearance} breaks down visual quality on PartVerse-XL and PartObjaverse-Tiny across all views, the input view alone, novel views, and zoomed-in individual parts, adding DINO similarity alongside LPIPS and CLIP. Our method outperforms both OmniPart and FullPart on every metric.

\begin{figure*}[t]
    \centering
    \includegraphics[width=0.82\linewidth]{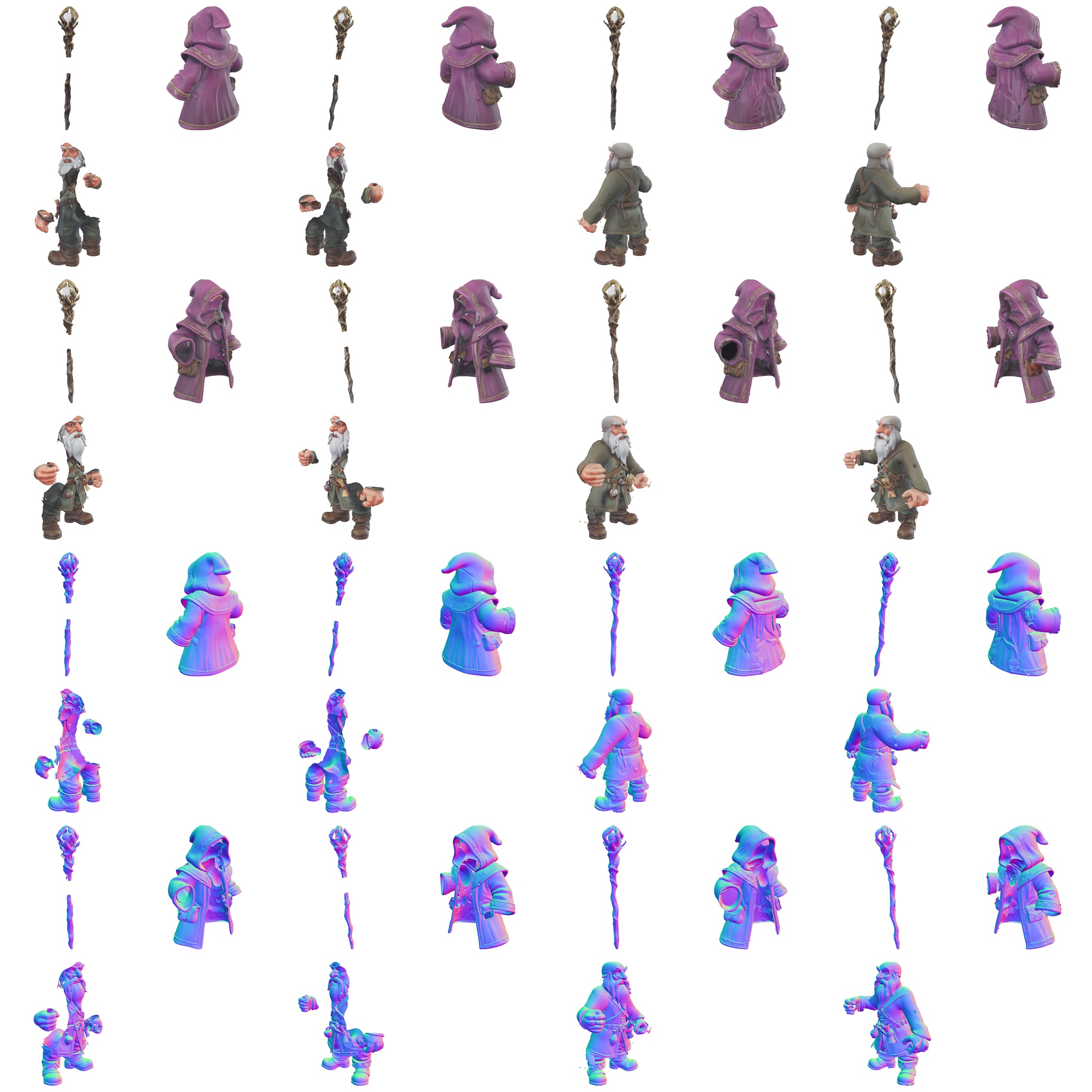}
    \caption{\textbf{Example pairwise comparison image provided to the VLM judge.}
    Left: segmented parts without completion (\emph{+ upsampling probe}); right: completed parts (\emph{+ completion}) on the wizard.
    Each side arranges four viewpoints of the isolated parts with RGB renders (top) above their corresponding surface normal maps (bottom), making missing interiors and open cuts clearly visible.}
    \label{fig:judge_input}
\end{figure*}

\paragraph{Perceptual Evaluation of Parts.}
Following the GPTEval3D~\cite{gpteval3d} pairwise ELO protocol, we adapt the input rendering and rubric to isolated 3D parts while retaining its comparison layout, answer parsing, and ELO fitting.
To ensure full reproducibility, we use an open-weights VLM judge, Qwen3.5-35B-A3B (FP8, default sampling: temperature $1.0$, top-$p$ $0.95$, top-$k$ $20$, reasoning disabled).
Each ablation variant is rendered from four viewpoints (azimuths $45^{\circ}, 135^{\circ}, 225^{\circ}, 315^{\circ}$; elevation $15^{\circ}$) using shared cameras across variants.
Each view arranges all parts in a consistent grid, with every part isolated and enlarged to fill its cell so occluded interiors are clearly visible.
A comparison image places two variants side by side (Fig.~\ref{fig:judge_input}), each showing the four RGB views above their corresponding normal maps.
Given this image, a short object caption, and the rubric in Fig.~\ref{fig:judge_prompt}, the judge selects left, right, or tie across six criteria: part completeness, plausibility, boundary quality, texture quality, geometry detail, and overall quality.
All variant pairs are evaluated on all 15 in-the-wild objects (shown in Fig.~\ref{fig:judge_samples}) with three samples per direction and swapped left/right orderings to cancel position bias (unparseable responses are discarded).
ELO scores are fitted per criterion with the training-free readout anchored at 1000; Main Paper Table~2 reports the overall score.

\begin{figure*}[t]
\begin{lstlisting}[style=prompt]
Our task here is to compare two part decompositions of the same 3D object.
Both were made from the same input image; each is a set of separate 3D parts (for example a figure's body, clothing and accessory, or the bricks of a toy tower).
We want to decide which decomposition has the better parts according to the provided criteria.

[...]

We would like to compare the two decompositions from the following aspects:

1. Part Completeness. Look at each part on its own. An ideal part is a complete, closed object: the surface that was hidden behind or inside other parts exists and is filled in sensibly. Open holes, missing sides, paper-thin shells and flat cut faces where the part was sliced out of the object are defects.

2. Part Plausibility. Imagine each part as a standalone 3D asset. Determine which decomposition has parts that look more natural and solid. Pay attention to fragments of neighbouring parts stuck to a part, floating or duplicated pieces, extra blobs of meaningless geometry, and parts that are broken into several disconnected pieces.

3. Boundary Quality. Focus on the borders along which the parts were separated from each other. Clean, smooth borders that follow the natural seam between the components are desired; ragged, jagged, noisy or leaking borders are defects.

4. Part Texture Quality. Focus on the RGB renderings. The texture of each part should be sharp and consistent over the whole part, including the surface that was hidden in the assembled object. Blurry, smeared, blank, wrongly coloured or noisy texture on parts is a defect.

5. Part Geometry Details. Focus on the normal maps. The geometry of each part should accurately represent the intended shape with well-organised detail. Note that meaningless noise is not considered high-frequency detail.

6. Considering all the aspects above, which decomposition has the better parts overall?

[...]
\end{lstlisting}
\caption{\textbf{Instruction given to the judge (abridged).} Omitted at the marks: the description of the image layout, and the answer format, which is that of GPTEval3D~\cite{gpteval3d} (a short analysis per criterion, then one choice per criterion among left, right and cannot decide).}
\label{fig:judge_prompt}
\end{figure*}

\begin{figure*}[t]
    \centering
    \IfFileExists{figures/suppl/judge_samples.jpg}{%
        \includegraphics[width=0.64\linewidth]{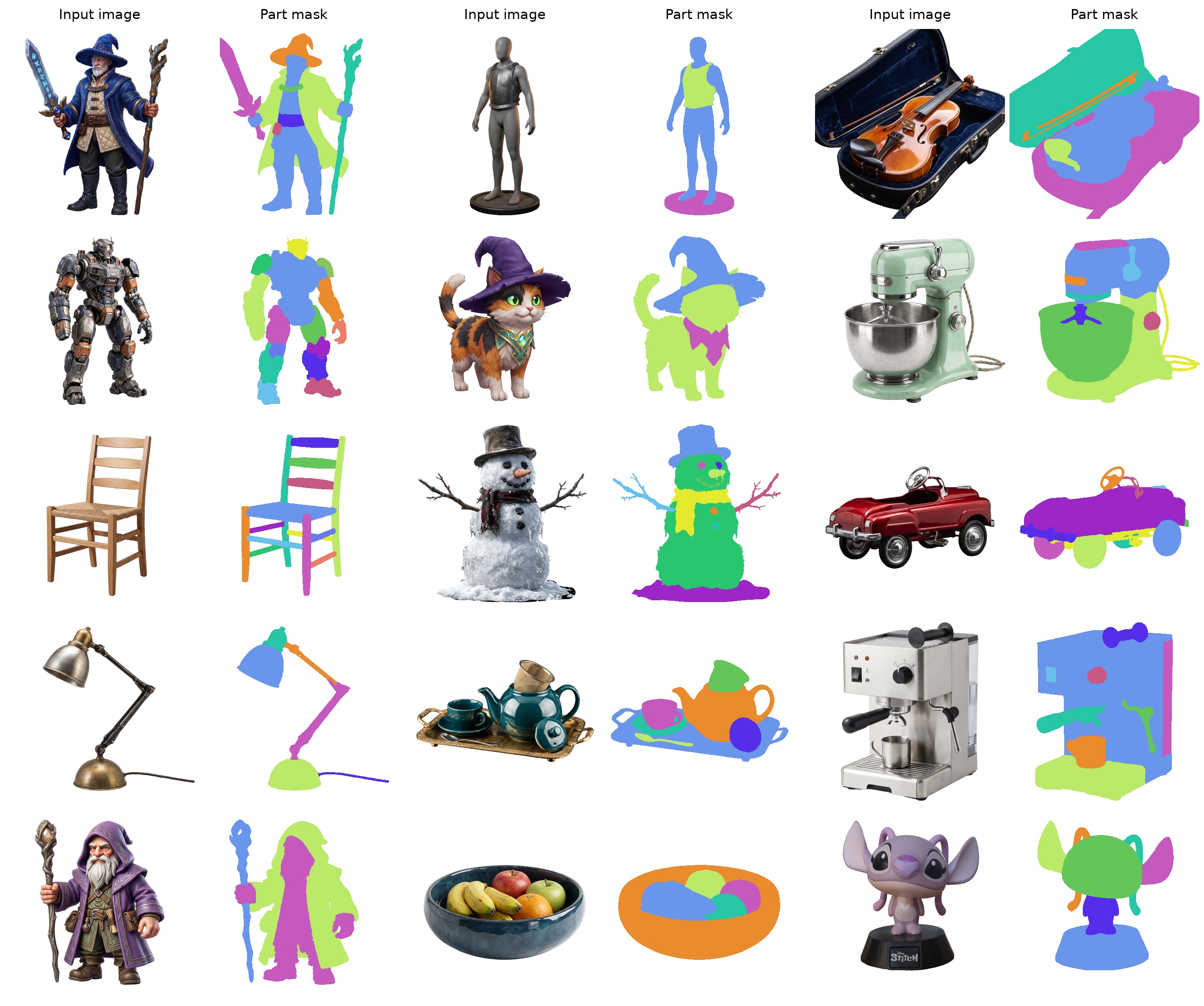}%
    }{%
        \fbox{\parbox[c][4cm][c]{0.95\linewidth}{\centering Placeholder: figures/suppl/judge\_samples.jpg}}%
    }
    \caption{\textbf{In-the-wild evaluation set for perceptual part quality.}
    All 15 in-the-wild input images used for the GPTEval3D~\cite{gpteval3d} ablation in Main Paper Table~2.}
    \label{fig:judge_samples}
\end{figure*}

\begin{table}[t!]
\centering
\footnotesize
\setlength{\tabcolsep}{5pt}
\caption{\textbf{Extended geometry: part-level F-score thresholds on PartVerse-XL and PartObjaverse-Tiny.}
Evaluated across $\tau \in \{0.01, 0.02, 0.05, 0.1\}$ (F@0.05 repeated from Table~1 for reference).
$^{*}$~Image-only input, without part masks.
Best results in \textbf{bold}, second \underline{underlined}.}
\label{tab:ext_fscore}
\begin{tabular}{@{}l cccc@{}}
\toprule
Method & F@0.01$\uparrow$ & F@0.02$\uparrow$ & F@0.05$\uparrow$ & F@0.1$\uparrow$ \\
\midrule
\multicolumn{5}{@{}l}{\textit{PartVerse-XL test set (100 objects)}} \\
PartCrafter$^{*}$~\cite{partcrafter}                     & 0.090 & 0.159 & 0.318 & 0.521 \\
PartPacker$^{*}$~\cite{partpacker}                       & 0.165 & 0.256 & 0.385 & 0.487 \\
X-Part$^{*}$~\cite{xpart}                                & 0.363 & 0.507 & 0.701 & 0.821 \\
HoloPart$^{*}$~\cite{holopart}                           & 0.352 & 0.495 & 0.676 & 0.818 \\
\addlinespace[2pt]
SegviGen~\cite{segvigen}                                 & \underline{0.403} & \underline{0.541} & 0.709 & 0.816 \\
AutoPartGen~\cite{autopartgen}                           & 0.264 & 0.417 & 0.646 & 0.790 \\
OmniPart\,+\,FullPart~\cite{fullpart}                    & 0.266 & 0.433 & 0.666 & 0.812 \\
OmniPart~\cite{omnipart}                                 & 0.363 & 0.520 & \underline{0.710} & \underline{0.822} \\
\textbf{Ours}                                            & \textbf{0.441} & \textbf{0.604} & \textbf{0.800} & \textbf{0.889} \\
\midrule
\multicolumn{5}{@{}l}{\textit{PartObjaverse-Tiny (200 objects)}} \\
PartCrafter$^{*}$~\cite{partcrafter}                     & 0.076 & 0.139 & 0.295 & 0.500 \\
PartPacker$^{*}$~\cite{partpacker}                       & 0.147 & 0.235 & 0.369 & 0.477 \\
X-Part$^{*}$~\cite{xpart}                                & 0.295 & 0.432 & 0.621 & 0.752 \\
HoloPart$^{*}$~\cite{holopart}                           & 0.282 & 0.419 & 0.598 & 0.749 \\
\addlinespace[2pt]
SegviGen~\cite{segvigen}                                 & \underline{0.350} & \underline{0.497} & \underline{0.679} & \underline{0.798} \\
AutoPartGen~\cite{autopartgen}                           & 0.220 & 0.366 & 0.605 & 0.753 \\
OmniPart\,+\,FullPart~\cite{fullpart}                    & 0.223 & 0.383 & 0.623 & 0.775 \\
OmniPart~\cite{omnipart}                                 & 0.304 & 0.473 & 0.673 & 0.793 \\
\textbf{Ours}                                            & \textbf{0.377} & \textbf{0.542} & \textbf{0.739} & \textbf{0.838} \\
\bottomrule
\end{tabular}
\end{table}

\begin{table*}[t!]
\centering
\footnotesize
\setlength{\tabcolsep}{5.5pt}
\caption{\textbf{Extended appearance evaluation on PartVerse-XL and PartObjaverse-Tiny.}
LPIPS, CLIP, and DINO scores across full-object, input-view, novel-view, and zoomed-part renders (object and zoomed-part LPIPS/CLIP repeated from Table~1 for reference).
Best results in \textbf{bold}, second \underline{underlined}.}
\label{tab:ext_appearance}
\begin{tabular}{@{}l ccc ccc ccc ccc@{}}
\toprule
& \multicolumn{3}{c}{All Views (Object)} & \multicolumn{3}{c}{Input View} & \multicolumn{3}{c}{Novel Views} & \multicolumn{3}{c}{Zoomed Part} \\
\cmidrule(lr){2-4} \cmidrule(lr){5-7} \cmidrule(lr){8-10} \cmidrule(l){11-13}
Method & LPIPS$\downarrow$ & CLIP$\uparrow$ & DINO$\uparrow$ & LPIPS$\downarrow$ & CLIP$\uparrow$ & DINO$\uparrow$ & LPIPS$\downarrow$ & CLIP$\uparrow$ & DINO$\uparrow$ & LPIPS$\downarrow$ & CLIP$\uparrow$ & DINO$\uparrow$ \\
\midrule
\multicolumn{13}{@{}l}{\textit{PartVerse-XL test set (100 objects)}} \\
OmniPart + FullPart~\cite{fullpart}                  & 0.114 & 0.864 & 0.755 & 0.099 & 0.873 & 0.797 & 0.117 & 0.863 & 0.750 & 0.285 & \underline{0.788} & \underline{0.505} \\
OmniPart~\cite{omnipart}                             & \underline{0.099} & \underline{0.871} & \underline{0.783} & \underline{0.083} & \underline{0.887} & \underline{0.823} & \underline{0.102} & \underline{0.869} & \underline{0.778} & \underline{0.273} & 0.786 & 0.475 \\
\textbf{Ours}                                        & \textbf{0.087} & \textbf{0.902} & \textbf{0.817} & \textbf{0.070} & \textbf{0.920} & \textbf{0.866} & \textbf{0.088} & \textbf{0.899} & \textbf{0.811} & \textbf{0.245} & \textbf{0.803} & \textbf{0.549} \\
\midrule
\multicolumn{13}{@{}l}{\textit{PartObjaverse-Tiny (200 objects)}} \\
OmniPart + FullPart~\cite{fullpart}                  & 0.128 & 0.852 & 0.752 & 0.110 & 0.862 & 0.790 & 0.132 & 0.851 & 0.747 & 0.289 & 0.780 & \underline{0.488} \\
OmniPart~\cite{omnipart}                             & \underline{0.112} & \underline{0.858} & \underline{0.778} & \underline{0.092} & \underline{0.873} & \underline{0.820} & \underline{0.116} & \underline{0.857} & \underline{0.773} & \underline{0.270} & \underline{0.784} & 0.483 \\
\textbf{Ours}                                        & \textbf{0.098} & \textbf{0.887} & \textbf{0.810} & \textbf{0.079} & \textbf{0.903} & \textbf{0.855} & \textbf{0.101} & \textbf{0.885} & \textbf{0.804} & \textbf{0.236} & \textbf{0.795} & \textbf{0.526} \\
\bottomrule
\end{tabular}
\end{table*}

\section{Implementation Details}
\label{sec:impl_details}

\paragraph{Frozen Backbones and Layer Selection.}
Our primary backbone is the pretrained TRELLIS.2~\cite{trellis2} image-to-3D generator conditioned on a frozen DINOv3~\cite{dinov3} image encoder, with all generator and decoder weights kept strictly frozen.
We extract head-averaged cross-attention maps at the first denoising step ($t = 1$) from 18 informative intermediate layers across the three rectified-flow transformer stages: layers 16--21 and 23 of the structure stage, layers 4, 7, 8, 10, 11 and 12 of the shape stage, and layers 7, 10, 11, 12 and 14 of the texture stage.
For the backbone generalization experiments in Sec.~\ref{sec:other_slat}, both generators are conditioned on a frozen DINOv2 encoder, and we again take 18 (layer, step) pairs per model, chosen from the training-free readout's accuracy in each layer and step on 597 procedural views.
For TRELLIS, these are layers 5, 6, 7, 8 and 10 of the structure stage at $t = 0.76$ and layers 4, 6 and 7 at $t = 0.49$, and layers 3, 4, 5, 7, 8, 9 and 11 of the latent stage at $t = 0.76$ and layers 3, 7 and 9 at $t = 0.49$ (steps 12 and 19 of 25).
For Direct3D-S2, all 18 come from its dense structure stage: layers 1, 2 and 4--11 at $t = 0.69$, layers 4--6 at $t = 0.79$ and at $t = 0.51$, and layers 5 and 7 at $t = 0.90$ (steps 36, 30, 42 and 20 of 50).
The training-free readout uses layer 7 of TRELLIS's latent stage at $t = 0.76$ and layer 5 of Direct3D-S2's dense stage at $t = 0.69$.

\paragraph{Attention Probe Architecture.}
The attention probe $f_\theta$ (112K parameters) operates on occupied cells $v \in \mathcal{V}$ of the coarse $64^3$ sparse grid.
For each cell $v$ and candidate part $k$, the input vector $\phi_k(v)$ (81 values) concatenates the four cues of Sec.~3.2 and the centroid and log area of $M_k$.
A shared per-part MLP embeds $\phi_k(v)$ into $D = 32$ channels, followed by five residual $3 \times 3 \times 3$ sparse convolutions (16 channels, dilations 1, 2, 4, 8 and 1, giving the $33^3$ receptive field) with GELU activations and no normalization.
Cross-part context is exchanged at each block via mean- and max-pooling over $k$, preserving permutation equivariance across arbitrary part counts $K$, and a final linear head outputs one logit per part.
The \emph{none} class is one more column with zero inputs, scored by the same network.

\paragraph{Upsampling Probe Architecture.}
The upsampling probe $g_\psi$ (51K parameters) refines part probabilities progressively across the four sparse octree decoder levels ($64^3 \to 128^3 \to 256^3 \to 512^3 \to 1024^3$).
At each level, a projection layer maps the frozen decoder features (subdivision logits and 32 principal components of the hidden state) and surface statistics (mean and standard deviation of colour, material and decoder outputs over the cell's $1024^3$ descendants) into a cell embedding $e_c \in \mathbb{R}^{32}$.
Each child cell $c$ of a mixed parent (top part probability below 0.999) applies single-head local cross-attention with relative 3D positional embeddings over its parent's $3^3$ neighborhood $\mathcal{W}(c)$ to aggregate parent probabilities $\tilde{p}_k(c)$, which are refined by a shared MLP head (hidden dimension 32) conditioned on $\tilde{p}_k(c)$, $\cos(e_c, \bar{e}_k)$, and $e_c$.
Child cells of pure parents bypass refinement and inherit their parent probabilities directly.

\paragraph{Procedural Data Generation and Probe Training.}
We generate about 3,000 procedural primitive assemblies in Blender from randomized primitives (superquadrics, boxes, ellipsoids, cylinders, capsules, cones, blobs, brackets, holed shapes; 3 to 40 parts, with bumps, notches, taper, twist, and bend deformations), grown via random attachment, contact, overlap, and floating patterns with randomized PBR materials.
Each scene is rendered from a random viewpoint and reconstructed with the frozen generator; ground-truth part labels are transferred onto the generator's voxels when at least 60\% of them lie within 1.5 voxels of the registered ground truth.
Both probes are trained on a single NVIDIA RTX 6000 Ada GPU with AdamW and soft cross-entropy against the transferred part shares.
The attention probe uses a learning rate of $10^{-3}$, up to 40 epochs with early stopping, and $3\times$ weight on mirror-twin and \emph{none} cells; the upsampling probe uses a learning rate of $3\times10^{-3}$ with cosine decay, 1,500 iterations of batch 8, a total-variation seam term (weight 0.5), and coarse inputs perturbed to imitate the attention probe's errors.
Training takes about 30~minutes for the attention probe and 15~minutes for the upsampling probe.

\paragraph{In-Place Part Completion Inference.}
For each segmented part $k$, we construct a thin surface-band anchor (the cells within 0.75 cells of its own faces seen from outside, closed by half an object cell to seal small cut openings) inside a uniformly scaled bounding box whose longest side spans $64^3$ cells with a 5\% margin; parts with more than 80k active cells keep their cut mesh.
The image condition is zoomed in the same way: the part's cut-out is cropped on its projected box from the full-resolution input photo rather than the generator's downsampled copy, so small parts are seen at the input's native detail when it is available.
In the structure stage, we encode the anchor into $z_k$ and select the SDEdit starting noise $t_m$ according to the 2D visual evidence available for the part: a part covering at least $30\%$ of the object's foreground mask and split into two or more 2D components retains abundant visible pixels (non-dropped DINOv3 tokens) to guide synthesis across the occluded gap and uses stronger re-noising ($t_m = 0.85$, Main Paper Sec.~3.3), whereas all other parts have either fewer visible pixels to constrain high-noise generation or a single contiguous mask and stay closer to their 3D surface anchor at $t_m = 0.65$.
We then denoise with TRELLIS.2's schedule (12 steps, CFG 7.5) while dropping DINOv3 image tokens where another part's pixels lie within 2 patches of the part; new cells are kept only inside the space the object encloses.
Across all self-attention layers of the structure, shape, and texture stages, we apply context-aware reference self-attention (Main Paper, Eq.~4): part $k$ attends to the synchronized full-object reference restricted to the cells $\mathcal{S}_k$ labeled as part $k$, with their 3D positional embeddings mapped into part $k$'s normalized frame (using guidance weight 0.5 in the 512 shape pass).
In the shape stage ($512 \rightarrow 1024$ cascade, 12 steps each, CFG 3), hard latent resets on the known surface cells are enforced during the coarse 512 pass and released for the final 1024 refinement pass, and held throughout the texture stage (12 steps, CFG 5).
We use a single seed; if a part's 2D mask and completed 3D mesh both remain split into disconnected pieces, we re-run completion with stronger re-noising at $t_m = 0.85$ and $0.95$.

\paragraph{2D Priors for In-the-Wild and Edited Inputs.}
For in-the-wild images without ground-truth masks, 2D part masks are obtained with SAM3~\cite{sam3} (official \texttt{facebook/sam3} checkpoint), prompted per part with short noun phrases or point clicks; for text prompts, detections above a confidence of 0.3 are kept and the phrasing with the highest score is chosen, the main body is taken as the whole object minus all other parts, and small holes and islands are cleaned up.
For interface and joinery control (Sec.~3.4 and Sec.~\ref{sec:control_analysis}), isolated part images $I_k$ are edited with Qwen-Image-2.1~\cite{qwenimage} (30 steps, 1328\,px, no classifier-free guidance) from a short text prompt, and passed directly to part completion with all foreground DINOv3 tokens intact.

\section{Extended Related Work}
\label{sec:extended_related_work}

As noted in Main Paper Sec.~2, we provide a broader review of object-level 3D generation here, tracing the progression from 2D lifting and multi-view reconstruction to the native structured-latent generators that underpin our framework, along with recent multimodal foundation models for 3D part segmentation.

\paragraph{Optimization-based 2D-to-3D lifting.}
Early open-vocabulary 3D generation methods bypass 3D training data by distilling pretrained 2D text-to-image diffusion priors into 3D representations via Score Distillation Sampling (SDS).
DreamFusion~\cite{dreamfusion} optimizes a Neural Radiance Field (NeRF) per prompt, while subsequent works improve geometric sharpness, texture fidelity, and convergence speed through coarse-to-fine mesh optimization~\cite{magic3d}, variational score distillation~\cite{prolificdreamer}, and 3D Gaussian Splatting~\cite{dreamgaussian}.
Despite strong semantic generalization, per-asset optimization is slow, prone to multi-view Janus artifacts, and produces entangled radiance fields or monolithic surfaces without part structure.

\paragraph{Multi-view diffusion and feed-forward reconstruction.}
To amortize 3D synthesis into seconds, a large body of work adapts 2D diffusion models to synthesize consistent multi-view images from a single input view~\cite{zero123,mvdream,syncdreamer,wonder3d}.
Paired with large-scale 3D datasets~\cite{objaverse}, feed-forward reconstructors map single- or sparse-view images directly into 3D representations: Large Reconstruction Models (LRM)~\cite{lrm} predict triplane NeRFs via a transformer backbone, while follow-ups extend this paradigm to 3D Gaussians~\cite{lgm}, convolutional triplanes~\cite{crm}, and differentiable meshes~\cite{instantmesh,meshlrm}.
While fast and generalizable, multi-view lifting remains bottlenecked by cross-view geometric inconsistencies from the 2D generator and reconstructs only the visible exterior shell as a single monolithic mesh.

\paragraph{Native 3D latent diffusion and flow models.}
Native 3D generative models address multi-view inconsistency by learning diffusion or rectified-flow priors directly in a compressed 3D latent space.
Early native models operate on point clouds or implicit functions~\cite{pointe,shape}.
Following 3DShape2VecSet~\cite{3dshape2vecset}, which encodes 3D geometry into compact, unordered sets of latent vectors, modern vector-set diffusion transformers scale effectively to high-resolution, open-world asset generation in Michelangelo~\cite{michelangelo}, CLAY~\cite{clay}, CraftsMan~\cite{craftsman}, Direct3D~\cite{direct3d}, Hunyuan3D~2.0~\cite{hunyuan3d2}, and TripoSG~\cite{triposg}.
Although vector-set generators achieve high geometric quality, their latent tokens are permutation-invariant and lack an explicit 3D spatial grid, making direct spatial probing, local feature readout, or in-place part editing non-trivial without retraining.

\paragraph{Structured-latent 3D generators.}
Structured-latent generators combine native 3D synthesis with explicit spatial locality by anchoring latent tokens onto a sparse 3D voxel or octree hierarchy.
XCube~\cite{xcube} demonstrates hierarchical sparse-voxel latent diffusion for large-scale 3D scenes and objects.
TRELLIS~\cite{trellis} introduces a unified structured latent (SLat) defined over active sparse voxels, enabling flexible decoding into meshes, radiance fields, or 3D Gaussians from a single image.
Direct3D-S2~\cite{direct3ds2} scales this paradigm to gigascale high-resolution synthesis via spatial sparse attention, while TRELLIS.2~\cite{trellis2} advances geometric and PBR material fidelity through compact native structured latents decoded progressively up to $1024^3$ resolution.
Crucially, because structured-latent transformers condition spatially localized 3D tokens directly on 2D visual features via cross-attention, they naturally develop emergent part-level correspondences between 3D volume and 2D image regions---the property our lightweight probes and in-place part completion unlock without any 3D part annotations.

\paragraph{Promptable 3D part segmentation.}
Complementing the 3D segmentation methods in Main Paper Sec.~2~\cite{partfield,p3sam,sampart3d,partslip,samesh,point2part}, PartLLM~\cite{partllm} unifies coarse-to-fine decomposition, text queries, and 3D point prompts via an autoregressive multimodal language model.
Unlike supervised 3D segmentation models that partition an existing surface without reconstructing occluded interiors, our method generates complete, self-contained 3D parts from a single image with zero 3D part annotations.

\section{Extended Discussion}
\label{sec:discussion}

While our framework achieves strong quantitative and qualitative performance without 3D part supervision, several directions remain open for future work.
First, training-free in-place completion can occasionally leave small surface holes or noisy geometry on heavily occluded backfaces; pairing our part probes with dedicated part-completion priors could further improve interior reconstruction.
Second, because parts are completed individually, inference time scales linearly with part count, which could be accelerated via batched or amortized part decoding.
Finally, as our probes and completion operate directly on top of a frozen backbone, our approach will naturally benefit from future advances in structured-latent 3D generators.

\end{document}